\documentclass{article} 

\usepackage{iclr2027_conference,times}

\usepackage[utf8]{inputenc}     
\usepackage[T1]{fontenc}        
\definecolor{mydarkred}{rgb}{0.7,0,0}
\definecolor{mydarkgreen}{rgb}{0,0.4,0}
\usepackage[colorlinks, linkcolor=mydarkred, citecolor=mydarkgreen]{hyperref}
\usepackage{url}
\usepackage{booktabs}           
\usepackage{amsfonts}           
\usepackage{nicefrac}           
\usepackage{microtype}          
\usepackage[dvipsnames,table]{xcolor} 
\usepackage[amsthm]{ntheorem}
\usepackage{amsmath, amssymb, amsfonts}
\usepackage[capitalize,nameinlink,noabbrev]{cleveref}
\usepackage{bm, bbm}
\usepackage{graphicx}
\usepackage{multicol, multirow}
\usepackage{enumitem}
\usepackage{inconsolata}
\usepackage[toc,page,header]{appendix}
\usepackage{titletoc}
\usepackage{wrapfig}
\usepackage{mathtools}
\usepackage{listings}
\usepackage{algorithm}          
\usepackage{algpseudocode}      
\usepackage{siunitx}
\usepackage{lipsum}
\usepackage{todonotes}
\usepackage{subcaption}
\usepackage{xspace}
\usepackage{caption}

\usepackage[utf8]{inputenc}
\usepackage[T1]{fontenc}
\usepackage{hyperref}
\usepackage{url}
\usepackage{booktabs}
\usepackage{xcolor}
\usepackage[most]{tcolorbox}
\usepackage{enumitem}
\usepackage{capt-of}
\theoremstyle{plain}
\newtheorem{theorem}{Theorem}[section]
\newtheorem{proposition}[theorem]{Proposition}

\newtheorem{lemma}[theorem]{Lemma}

\theoremstyle{definition}
\newtheorem{definition}[theorem]{Definition}

\theoremstyle{remark}
\newtheorem{remark}[theorem]{Remark}
\newtheorem{example}[theorem]{Example}
\newif\ifshowrev \showrevtrue          
\ifshowrev
  \newcommand{\rev}[1]{{\color{black}#1}}          
  \newenvironment{revblock}{\color{black}}{}        
\else
  \newcommand{\rev}[1]{#1}
  \newenvironment{revblock}{}{}
\fi

\renewcommand{\paragraph}[1]{\par\textbf{#1}}

\newcommand{\ose}{\textsc{OSE}}
\newcommand{\hex}{\textsc{HEX}}

\newcommand{\pth}{p_\theta}
\providecommand{\rank}{\mathrm{rank}}
\newcommand{\pass}{\text{pass@}N}
\providecommand{\dd}{\mathrm{d}}
\newcommand{\Abar}{\bar{A}}

\newcommand{\question}[1]{\noindent\textbf{Question.} #1}
\newcommand{\result}[1]{\noindent\textbf{Result.} #1}
\newcommand{\plan}[1]{}

\usepackage{amsmath,amsfonts,bm}

\def\eqref#1{equation~\ref{#1}}
\def\Eqref#1{Equation~\ref{#1}}

\def\1{\bm{1}}

\DeclareMathAlphabet{\mathsfit}{\encodingdefault}{\sfdefault}{m}{sl}
\SetMathAlphabet{\mathsfit}{bold}{\encodingdefault}{\sfdefault}{bx}{n}

\newcommand{\E}{\mathbb{E}}

\newcommand{\KL}{D_{\mathrm{KL}}}

\DeclareMathOperator*{\argmax}{argmax}

\newcommand{\PL}{\mathrm{PL}}
\newcommand{\Gumbel}{\mathrm{Gumbel}}

\providecommand{\dd}{\mathrm{d}}

\definecolor{periwinkleline}{HTML}{5B6BB5} \definecolor{periwinkleback}{HTML}{ECEEF9}

\newtcolorbox{takeawaybox}[1][steel]{
  enhanced, breakable,
  colback=#1back, colframe=#1line,
  boxrule=0.8pt, arc=2pt,
  left=6pt, right=6pt, top=4pt, bottom=4pt, boxsep=1pt,
  before skip=8pt, after skip=8pt,
}

\NewDocumentCommand{\takeaway}{o O{steel} m}{%
  \begin{takeawaybox}[#2]\IfValueT{#1}{\textbf{#1}\ }#3\end{takeawaybox}}

\title{Sample the Order, Not the Token: \\
Test-Time Scaling for Masked Diffusion Language Models}

\author{
\hspace{-20pt}
  Maryam Hashemzadeh$^{1,2,3,6}$
  \;
  Jerry Huang$^{1,2,3}$ \; Sarath Chandar$^{1,2,4,5,\dagger}$ \; {Marc-Alexandre Côté$^{2,6,\dagger}$ }
  \\
  \begin{tabular}{ccc}
  \multicolumn{3}{c}{
    $\dagger$ \, \textit{Equal supervision}
  } \\ [0.5em]
  $^{1}$Chandar Research Lab & 
  $^{2}$Mila -- Quebec AI Institute &
  $^{3}$Universit\'e de Montr\'eal \\ 
  $^{4}$Polytechnique Montr\'eal & 
  $^{5}$Canada CIFAR AI Chair &
  $^{6}$Microsoft Research
  \end{tabular}
}

\iclrfinalcopy 
\begin{document}

\maketitle

\begin{abstract}

Standard test-time scaling methods like temperature-sampled self-consistency are highly effective for autoregressive models, but we show it is not true for masked diffusion language models (dLLMs) \rev{with their default samplers}.
Attempting to scale dLLMs via temperature sampling collapses generation length and plummets accuracy (e.g., from 35\% to 6\% on MATH500), failing to yield the diversity required for ensembling. Motivated by this misalignment, we propose Order-Space Exploration (OSE), a novel decoding strategy demonstrating that dLLM diversity should originate from the order of token generation, not the token distribution itself. We first observe that a perfect model's answer distribution is invariant to unmasking order, thus shuffling this schedule yields \rev{diversity that keeps the answer distribution unchanged at exactness,} driven entirely by the model's internal disagreement across generation paths, avoiding the accuracy penalty of temperature scaling. 
OSE introduces a one-parameter Plackett–Luce perturbation of the sampler's position ranking and aggregates the $N$ draws with a majority vote over their answers.
Empirically, OSE raises answer diversity by 
2--5$\times$ while leaving single-draw accuracy unchanged.
This unlocks test-time scaling for dLLMs, beating standard self-consistency on \texttt{Dream} by up to 45.5 points on a variety of downstream tasks. \rev{A block decoder with a temperature tuned per task reaches a similar vote, but its best temperature changes from task to task and a wrong one breaks long generation; \ose{} uses one fixed setting at the default temperature.}
Additionally, OSE rollouts restore the learning signal in \textsc{GRPO}, removing nearly all zero-gradient steps on generation tasks and about half on multiple choice. It improves the trained policy where the base model has room to learn (+7.6 on \textsc{MATH500}, +8.5 on \textsc{Countdown}), with no change to the model or the inference cost.

\end{abstract}

\section{Introduction}

Test-time scaling is the practice of buying accuracy with inference compute instead of training. Its simplest and most widely used form is self-consistency~\citep{DBLP:conf/iclr/0002WSLCNCZ23}: sample several reasoning chains, parse each final answer, and return the plurality. Its premise is that samples differ. For auto-regressive models this is arranged by sampling tokens at a temperature above zero, which trades a little per-sample quality for the diversity that voting needs.

Unlike auto-regressive causal models, masked diffusion language models (dLLMs)~\citep{diffusionlm-neurips2022, diffbert-acl2023, llada-neurips2025, dream7b, simplifiedmd-neurips2024, simplemdlm-neurips2024, radd-iclr2025} generate text by iteratively converting noise or masks into tokens and can therefore `generate' multiple tokens in parallel. This leads to an additional consideration: \textit{which positions should be sampled (or unmasked) and when?} 
\rev{The standard answer is to rank the masked positions by the model's confidence and commit the most confident ones first~\citep{llada-neurips2025, dream7b, DBLP:conf/icml/KimSKKC25, DBLP:conf/nips/Ben-HamuGSNK25}, and a growing line of work picks or learns a better single order~\citep{DBLP:journals/corr/abs-2502-03540, liu2026ni, DBLP:journals/corr/abs-2602-09501}.}
In this work, we challenge this orthodoxy. We first observe the settings under which \textsc{Dream}~\citep{dream7b} reports its headline accuracies (temperature 0.1, nucleus 0.9), where the confidence score is exactly zero at almost every masked position, as the nucleus contains a single token. The ranking is therefore decided by tie-breaking, and the tie-break commits the leftmost masked position. On \textsc{GSM8K}, 98.1\% of \textsc{Dream}'s commits fall exclusively at the leftmost masked position. The ``any-order'' sampler is auto-regressive in its realized order and thus deterministic. \rev{Test-time scaling methods for dLLMs vote over draws decoded with different block sizes at a raised temperature (\hex{}, \citealp{DBLP:journals/corr/abs-2510-05040}), regenerate from a kept prefix~\citep{DBLP:journals/corr/abs-2608-25311}, vote over the intermediate steps of one trajectory~\citep{DBLP:journals/corr/abs-2508-09138}, or search over orders and tokens~\citep{shen2026ots}. They draw their diversity from the temperature, the block schedule or a search, and none asks why the default sampler produces none.} On 43.7\% of \textsc{GSM8K} prompts, eight seeds return eight identical outputs; on \textsc{Countdown}, sixteen seeds return one answer. 
Thus self-consistency is exactly flat, while raising the temperature remains unhelpful. At 0.5, \textsc{Dream}'s \textsc{MATH500} accuracy falls from 35\% to 6\%, because \rev{the same temperature also ranks the positions, and} the padding tail is committed before the reasoning. \rev{This is a property of the sampler, not of dLLMs. With the ranking protected (Appendices~\ref{app:blockgrid},~\ref{app:decoupled}), token temperature is competitive on short answers, but needs per-task tuning and costs the single draw on long generation.}
Thus the overarching question becomes: \textit{where should a dLLM's diversity come from?} Our hypothesis is that one additional degree of freedom which dLLMs possess over auto-regressive models can be utilized: the order in which tokens are committed. 
This is based on two core arguments. 
First, for a model whose conditionals are the conditionals of a single joint distribution, every commit order is a different factorization of the same distribution, 
thus perturbing the order changes nothing\rev{; an exact denoiser samples the same distribution under any unmasking order~\citep{DBLP:conf/nips/Ben-HamuGSNK25}, and masked diffusion training is equivalent to training an any-order autoregressive model~\citep{DBLP:journals/corr/abs-2502-09992, DBLP:conf/icml/KimSKKC25}.}
Temperature, by contrast, changes the distribution of every conditional, and degrades even a perfect model. 
Second, when the model is not exactly order-consistent, the disagreement between orders is precisely the mutual information between order and output, which \rev{controls} the quality cost of perturbation \rev{(the cost goes to zero as it goes to zero)} and is at the same time the quantity an ensemble aggregates over. Order perturbation is exploration whose cost is \rev{controlled} by its own benefit.


\begin{figure}[t]
\centering
\includegraphics[width=\linewidth]{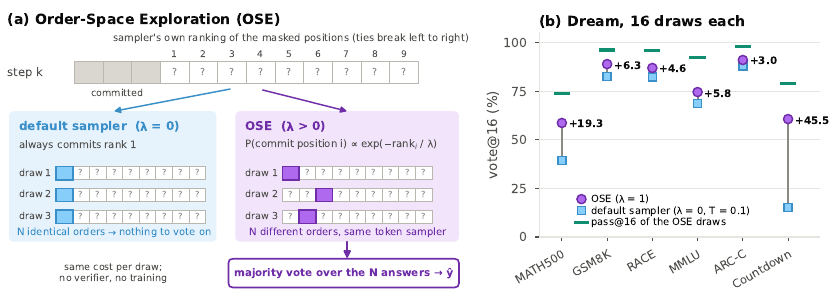}
\caption{\textbf{(a)} \ose: at every step the sampler's own ranking of the masked positions is perturbed (Plackett--Luce, strength $\lambda$), so $N$ draws commit in different orders while the token sampler is unchanged; the answers are majority-voted. At $\lambda=0$ every draw repeats the default order. \textbf{(b)} Dream, vote@16 on full test sets: \ose{}($\lambda=1$) against the default sampler ($\lambda=0$, $T=0.1$), with pass@16 of the \ose{} draws. 
}
\label{fig:overview}
\end{figure}

To test this hypothesis, we introduce a new inference-time approach,  \textbf{Order-Space Exploration} (\textsc{OSE}), which draws completions under a Plackett–Luce perturbation of the sampler's own ranking, controlled by a parameter $\lambda$ that recovers the default sampler at $\lambda = 0$, and aggregates them by plurality over canonicalised answers (\Cref{fig:overview}). 
Its training-time form, Order-Diverse GRPO, uses the same draws as rollouts and needs no importance correction, because order perturbation changes which canvases are visited, not which tokens are drawn at them. 

Using this approach, results on six tasks and two models demonstrate that $\lambda = 1$ raises answer diversity 2--5$\times$ with no single-draw cost; \textsc{OSE} beats self-consistency by 3.0 to 45.5 points, and order-perturbed rollouts remove the half to nine tenths of \textsc{GRPO} steps that carry no gradient. \rev{\ose{} is not the only source of diversity; its role is one that works with the sampler as deployed, with no change to the ranking or the temperature and no per-task tuning.}
Overall we summarize our contributions as:
\begin{itemize}[leftmargin=*]
    \item We analyze dLLM decoding, revealing that under standard settings, \textsc{Dream}'s confidence sampler is deterministic and strictly left-to-right, causing self-consistency to flatline and temperature to collapse outputs. Furthermore, the untempered confidence rules of \citet{DBLP:conf/icml/KimSKKC25} prematurely commit the end-of-text tail.
    \item We demonstrate that order perturbation incurs zero cost for order-consistent models, \rev{and that for a real model the cost goes to zero with} the order--output mutual information (unlike temperature, which \rev{never preserves the distribution}).
    \item We introduce \textsc{OSE}, a single-parameter sampler perturbation. We explain why likelihood-based selection fails on order draws, provide a span-restricted fix for small $N$, and formulate an RL rollout sampler that strictly eliminates importance weights.
    \item We demonstrate empirically that \ose{} significantly improves output diversity and self-consistency across multiple benchmarks, \rev{at the cost of a default draw (a \hex{} draw is 3--3.5$\times$ slower)}.
\end{itemize}

\section{Background}
 
\par\textbf{Masked diffusion language models} (dLLMs) denoise a sequence iteratively. The input is a prompt $q$ and a \emph{canvas} $s$ of $L$ positions, each holding either a token or a mask symbol, and for every masked position $i$ the model outputs a distribution over the vocabulary, $p_\theta(y_i \mid x)$. Training hides a random subset of the tokens of a text and minimizes the cross-entropy of the hidden tokens given the visible ones. Since any subset can be the visible one, the model learns to predict any position from any context; up to the weighting of the subsets this is an any-order auto-regressive objective \citep{DBLP:journals/corr/abs-2502-09992, DBLP:conf/icml/KimSKKC25}.
 
\par\textbf{Generation} starts from $L$ masks and fills them in $K$ steps, never re-masking. At step $k$, with canvas $s_k$ and masked set $M_k$, the sampler makes three separate decisions: \emph{1) how many} positions to fill, $n_k$, given by a schedule; \emph{2) which} positions, the commit set $C_k \subseteq M_k$, chosen by an ordering rule; and \emph{3) what} token goes at each, a draw from $p_\theta(y_i \mid s_k, q)$ for every $i \in C_k$. We call $\sigma = (C_1, \dots, C_K)$ the \emph{order}; since nothing is re-masked, $y$ and $\sigma$ together determine every $s_k$. \ose{} changes \textbf{2)} only.
 
\par\textbf{Samplers and self-consistency.} Throughout, $p_\theta(\cdot \mid s, q)$ is the distribution the sampler draws from: the model's prediction after temperature $T$ (logits divided by $T$), top-$k$ and top-$p$. Dream's sampler \citep{DBLP:journals/corr/abs-2508-15487} runs at $T = 0.1$, top-$p$ $0.9$, top-$k$ $50$, $K = L = 256$; it scores each masked position by the negative entropy of $p_\theta(\cdot \mid s_k, q)$ computed after these transforms, commits the $n_k$ highest, and breaks ties in favour of the leftmost position. LLaDA's sampler is d1's \texttt{generate} \citep{DBLP:conf/nips/ZhaoGZG25}: left-to-right \emph{blocks} of 32 positions, ranked inside the block by the probability of the most likely token, with greedy token draws ($T = 0$). Self-consistency \citep{DBLP:conf/iclr/0002WSLCNCZ23} draws $N$ completions, parses the final answer of each, and returns the \emph{plurality}; the draws differ only because tokens are sampled at a temperature above zero, which for an auto-regressive model is the only source of variety.

\section{Analysis of Existing Decoding Strategies}
\label{sec:diagnosis}
 
We first ask how existing samplers behave, using \texttt{Dream-7B-Instruct}~\citep{dream7b} at its default settings; \texttt{LLaDA} is covered at the end of this section and in Appendix~\ref{app:diagnosis}. Four facts stand out.
 
\begin{enumerate}[leftmargin=*,itemsep=1pt,topsep=2pt]
\item \emph{The confidence score is almost always zero.} The nucleus usually holds a single token, so the entropy is exactly $0$: at step 0 of a 256-token canvas 97\% of positions are tied at the top score, and ties persist to the last step (\cref{tab:ties}).
\item \emph{The tie-break makes the order left to right.} CUDA \texttt{topk} returns the lowest index, so 98.1\% of commits on \textsc{GSM8K} and 94.9\% on \textsc{Countdown} land at the leftmost masked position, with Spearman $1.000$ between step and position. Moving away from that order costs accuracy: $8.8$ points at $\lambda = 4$ and $44$ points for a uniform order (\cref{tab:ltr}).
\item \emph{Only batching has an impact.} Across seeds, 91--100\% of (prompt, draw) pairs are identical; what varies comes from batch composition, because padding length and \texttt{bf16} rounding flip near-ties. That noise is all self-consistency has to work with. At $N = 16$ it gains nothing on \textsc{GSM8K} ($82.8 \rightarrow 82.7$) or Countdown, and $1.8$--$5.2$ points elsewhere (\cref{tab:identity}).
\item \emph{Raising the temperature breaks the output.} The padding tail is where the model is most confident, so at higher $T$ it is committed before the reasoning and the answer is cut short.  \textsc{GSM8K} falls $81.1 \rightarrow 43.4$, \textsc{MATH500} $35.6 \rightarrow 15.7$, and mean content length $223 \rightarrow 27$ tokens (\cref{tab:tempgrid}).
\end{enumerate}

The last row of \cref{tab:ltr} matters for the design. The untempered confidence rules of \citet{DBLP:conf/icml/KimSKKC25} commit the end-of-text tail \emph{first} (Spearman $-0.93$) and leave 61--68\% of outputs empty. Any perturbation that lets the most confident positions win first fixes the length before the content, which \S\ref{sec:order-dist} is designed to avoid. \texttt{LLaDA} differs in two ways. Its default sampler is not deterministic across draws (it attends to left padding, so batch composition changes the output), and it tolerates temperature $0.9$ on short-answer tasks, so we also compare against a tuned temperature (\S\ref{sec:hex}).

\begin{table}[t]
\centering\small
\caption{Realized order and single-draw accuracy of Dream on GSM8K.}
\label{tab:ltr}
\resizebox{\linewidth}{!}{%
\begin{tabular}{lccc}
\toprule
order rule & leftmost commits & Spearman(step, position) & accuracy \\
\midrule
Entropy~\citep{dream7b} & 98.1\% & 1.000 & 82.7 \\
Uniform Random & 2.6\% & 0.00 & 38.5 \\
Untempered top-Probability / Margin \citep{DBLP:conf/icml/KimSKKC25} & 2.7\% / 2.4\% & $-0.93$ / $-0.92$  & 23.9 / 25.0 \\
\bottomrule
\end{tabular}}
\end{table}

\section{Order-Space Exploration}
\label{sec:method}

\ose{} changes one decision of the sampler: \emph{which} positions are filled next. The model, the token distribution, the temperature and the number of steps all stay as they are. We define the perturbation (\S\ref{sec:order-dist}), show why the order axis is cheap while the temperature axis is not (\S\ref{sec:free}), turn many draws into one answer (\S\ref{sec:aggregate}), and reuse the draws for RL (\S\ref{sec:grpo}). All proofs are in Appendix~\ref{app:proofs}.

\subsection{The order distribution}\label{sec:order-dist}

\paragraph{The perturbation.}
The default sampler scores every masked position, sorts the positions by that score, breaks ties in favour of the leftmost position, and fills the first $n_k$. We keep this sorted list and write $\rank_i \in \{1, \dots, |M_k|\}$ for the place of position $i$ in it, so rank~1 is the position the sampler fills next. \ose{} walks down the same list, but in a slightly random order: each position receives a weight that falls exponentially with its rank, and the commit set is drawn with these weights,
\begin{equation}
  w_i(\lambda) = \exp\!\big(-\rank_i/\lambda\big),
  \qquad
  C_k \sim \PL\big(w(\lambda),\, n_k\big),
  \label{eq:pl}
\end{equation}
where $\PL$ is the Plackett--Luce distribution, that is, sampling without replacement. We implement \eqref{eq:pl} with the Gumbel-top-$k$ trick \citep{DBLP:conf/icml/KoolHW19}. We draw independent $\Gumbel(0,1)$ noise $g_i$ at every masked position and commit the $n_k$ positions with the largest $-\rank_i + \lambda\, g_i$. For every $\lambda > 0$ this is an exact draw from \eqref{eq:pl} (Appendix~\ref{app:gumbel}). $\lambda$ is actually the size of the noise added to the ranking. At $\lambda = 0$ there is no noise and \ose{} reproduces the default sampler token for token; as $\lambda \to \infty$ the order becomes uniformly random. $\lambda$ is the only hyperparameter of \ose{}.

\paragraph{How large is the change?}
With one commit per step the rank of the filled position follows a geometric law with $\gamma = e^{-1/\lambda}$, so the default choice is kept with probability $1 - e^{-1/\lambda}$, the mean rank is about $\lambda + \tfrac12$, and the chance of reaching past rank $r$ is at most $e^{-r/\lambda}$ (Appendix~\ref{app:ranklaw}). 
At $\lambda=1$, the perturbation is highly localized. The baseline choice is retained $63\%$ of the time, roughly $1/3$ of commits advance by one or two positions, and the overall left-to-right order is strictly preserved (Spearman $\rho=1.000$, Table~\ref{tab:ltr}).
We perturb the \emph{ranks} and not the \emph{scores}. With $97\%$ of the scores tied (\S\ref{sec:diagnosis}), perturbing scores would commit the padding tail early and collapse the output (Appendix~\ref{app:leftmost}).

\begin{algorithm}[t]
\caption{Order-Space Exploration(\ose{})}
\label{alg:ose}
\footnotesize
\begin{algorithmic}[1]
\Require prompt $q$, length $L$, steps $K$, schedule $n_1..n_K$, base sampler $S$, perturbation $\lambda$, draws $N$
\For{$n = 1..N$ \textbf{in parallel} (one batch; draws are independent)}
  \State $x \gets [\mathrm{MASK}]^L$; seed the order noise with $(n, \text{seed})$
  \For{$k = 1..K$}
    \State $\text{logits} \gets f_\theta(q, x)$;\ \ $M \gets$ masked positions of $x$ \hfill $\triangleright$ one forward pass, as in $S$
    \State $\rank_i \gets$ rank of $i \in M$ by $s(\text{logits}_i)$, ties $\to$ leftmost \hfill $\triangleright$ $S$'s own order
    \State $C \gets$ top-$n_k$ of $(-\rank_i + \lambda\, g_i)$, \ $g_i \sim \Gumbel(0,1)$ \hfill $\triangleright$ $\lambda = 0 \Rightarrow S$'s commit set
    \State $x_i \gets S.\mathrm{sample\_token}(\text{logits}_i)$ for $i \in C$ \hfill $\triangleright$ $S$'s token rule, unchanged
  \EndFor
  \State $a^{(n)} \gets \mathrm{canonical}(\mathrm{extract\_answer}(x))$ \hfill $\triangleright$ None if no answer parses
\EndFor
\State \Return $\arg\max_a \#\{n : a^{(n)} = a\}$ \hfill $\triangleright$ majority vote; ties $\to$ earliest draw
\end{algorithmic}
\end{algorithm}

\paragraph{The output distribution.}
Fix an order $\sigma$. Every token is drawn from the sampler's own token distribution at its position, given $q$ and the canvas $s_k$ at that step:
\begin{equation}
  p_\theta(y \mid q, \sigma)
  = \prod_{k=1}^{K}\ \prod_{i \in C_k} p_\theta\big(y_i \mid s_k, q\big),
  \qquad
  p_\lambda(y \mid q)
  := \E_{\sigma \sim \pi_\lambda}\big[\, p_\theta(y \mid q, \sigma) \,\big].
  \label{eq:member}
\end{equation}
Here $p_\theta(\cdot \mid s_k, q)$ is the distribution the default sampler uses, the model's prediction after temperature $0.1$ and the nucleus cut, and $\pi_\lambda$ is the distribution over orders from \eqref{eq:pl}; nothing is remasked, so $y$ and $\sigma$ together fix every canvas. We call $p_\lambda$ the \emph{order mixture} where each order gives one member, all members share the same token distributions, and at $\lambda = 0$ the single member is the default sampler. \ose{} changes only which positions are drawn, never how a token is drawn.

\begin{remark}[interleaving and parallel commits]\label{rem:parallel}
Order and tokens are drawn in turn (Appendix~\ref{app:process}). With one commit per step, \Eqref{eq:member} is a chain-rule factorization; with several, the tokens in a commit set are drawn independently given $s_k$, the usual parallel-decoding error (Appendix~\ref{app:parallel}). The statements below assume $n_k = 1$.
\end{remark}

\subsection{Why order perturbation is distribution-preserving and temperature is not}\label{sec:free}

\begin{definition}[Order-Consistency]\label{def:oc}
$p_\theta$ is \emph{order-consistent} on $q$ if one joint distribution $P(\cdot \mid q)$ over outputs satisfies $p_\theta(y \mid q, \sigma) = P(y \mid q)$ for every order $\sigma$; equivalently, if its conditionals are the conditionals of a single joint.
\end{definition}

\begin{proposition}[Order perturbation is distribution-preserving; temperature is not]\label{prop:free}
If $p_\theta$ is order-consistent on $q$, then $p_\lambda(\cdot \mid q) = p_0(\cdot \mid q) = P(\cdot \mid q)$ for every $\lambda$, including $\lambda = \infty$. By contrast, for $p^{(T)}(x) \propto p(x)^{1/T}$ and $T \neq 1$, $p^{(T)} = p$ only if $p$ is uniform on its support or a point mass.
\end{proposition}

The first half states, for our sampler, that an exact denoiser samples the target under any unmasking order~\citep{DBLP:conf/nips/Ben-HamuGSNK25}. The \emph{distribution} is unchanged; draws under two orders are still unique. The second half states that temperature moves every conditional that is neither flat nor certain, so \rev{the order axis is distribution-preserving at \emph{every} $\lambda$} and the temperature axis only at $T = 1$.

The published conditionals are tempered, and tempered conditionals are in general not the conditionals of any joint (Example~\ref{ex:tempered}), so even an exact model is not order-consistent at $T = 0.1$. Different orders reach different outputs and the model is confident about each. \ose{} turns that disagreement into diversity, measured by the \emph{factorization inconsistency}
\begin{equation}
  \iota_\lambda(q)
  := \E_{\sigma \sim \pi_\lambda}\!\Big[
       \KL\big(p_\theta(\cdot \mid q, \sigma)\,\big\|\,p_\lambda(\cdot \mid q)\big)
     \Big]
  = I_\lambda(\sigma;\, y \mid q),
  \label{eq:iota}
\end{equation}
the average divergence of one member from the mixture, which is the mutual information between the order and the output. It is zero exactly when $p_\theta$ is order-consistent, and  quantifying the diversity inherent to the mixture.

\begin{proposition}[Diversity Cost Bound]\label{prop:mi}
For reward with $|R| \!\le\! \|R\|_\infty$ ($\|R\|_\infty \!=\! 1$ for accuracy),
\begin{equation}
  \E_{\sigma \sim \pi_\lambda}
    \Big|\, \E_{p_\lambda}[R] - \E_{p_\theta(\cdot \mid q, \sigma)}[R] \,\Big|
    \le \|R\|_\infty \sqrt{2\, \iota_\lambda(q)} ,
  \label{eq:pinsker}
\end{equation}
and $\big|\E_{p_\lambda}[R] - \E_{p_0}[R]\big| \le \|R\|_\infty \sqrt{2\, \KL(p_0 \| p_\lambda)}$ for the default sampler itself.
\end{proposition}

\rev{The bound is qualitative rather than tight: its right-hand side can exceed $1$ for realistic answer splits (an 8--1--1 split already does), so it does not predict the size of the cost. What it does guarantee is that the cost goes to zero as the disagreement between orders, $\iota_\lambda$, goes to zero:} a typical order draw, and the default sampler, are within $\sqrt{2\iota_\lambda}$ of the ensemble in expected reward. The quantity that creates the diversity is the quantity that bounds its cost\rev{, and we measure the cost itself as the change in single-draw accuracy (\cref{tab:main})}. However, temperature comes with no such guarantee.

\subsection{From many draws to one answer}\label{sec:aggregate}
\begingroup\color{black}


\paragraph{When is the vote right?}
Fix a prompt $q$ and a sampler, and let $p(a)$ be the probability that one draw returns the canonicalised answer $a$; for \ose{}, $p(a) = p_\lambda\big(a(y) = a \mid q\big)$, and an unparsable draw returns no answer. Let $a_\star$ be the correct answer, $p_\star := p(a_\star)$ the \emph{correct share} and $w := \max_{a \neq a_\star} p(a)$ the \emph{top-wrong share}. The plurality vote over $N$ independent draws returns the most frequent answer; we count a tie as wrong.

\begin{proposition}[Vote condition]\label{prop:vote}
Let $m := p_\star - w$ and let $K$ be the number of answers with $p(a) > 0$. If $m > 0$, the vote is wrong with probability at most $K e^{-N m^2/2}$. If $m < 0$, it is right with probability at most $e^{-N m^2/2}$. So as $N \to \infty$ the vote is right with probability tending to $1$ if $p_\star > w$, and to $0$ if $p_\star < w$.
\end{proposition}

The proof is Hoeffding's inequality on the count difference between $a_\star$ and each wrong answer (Appendix~\ref{app:aggregation}). The vote therefore depends on $p$ only through the margin $p_\star - w$, and Proposition~\ref{prop:vote} says what an order perturbation must do to help. For an order-consistent model $p$ does not depend on $\lambda$ (Proposition~\ref{prop:free}), so neither does the vote. For a real model, \ose{} changes $p$ through the factorization inconsistency, and it can raise the margin in two ways: raise $p_\star$, or spread the wrong mass over more answers so that $w$ falls. The first is limited: $p_\star$ is the single-draw accuracy, whose change Proposition~\ref{prop:mi} bounds. The second is not, and it is what we measure: over all twelve model--task pairs, the mean correct share moves by at most $2.3$ points, while the mean top-wrong share falls on every pair, by $0.5$ to $52$ points (Appendix~\ref{app:vote}, Figure~\ref{fig:vote}).

\paragraph{Diversity as intuition.}
The ambiguity decomposition \citep{krogh1995neural} explains why diversity is the right thing to buy. For the answer distribution $\bar p$ of $N$ draws, the squared error $\|\bar p - e_\star\|^2$ equals the average member error $\bar A = 2(1 - \text{single-draw accuracy})$ minus the Gini--Simpson diversity $D = 1 - \sum_a \bar p(a)^2$ \eqref{eq:ambiguity}. For a perturbation parameter $\rho$ ($\lambda$ or $T$) this error falls exactly when $\dd D/\dd\rho > \dd\bar A/\dd\rho$, and we call $\eta(\rho) := (\dd D/\dd\rho)/(\dd\bar A/\dd\rho)$ the \emph{exploration efficiency} (Appendix~\ref{app:aggregation}). 
For an order-consistent model $\dd\bar A/\dd\lambda = 0$ (Proposition~\ref{prop:free}), but then $D$ does not change either. An exact denoiser sampled at $T = 0.1$ is not order-consistent (Example~\ref{ex:tempered}), so $D$ can grow, and Proposition~\ref{prop:mi} bounds $\dd\bar A/\dd\lambda$.
Temperature moves every conditional, so $\bar A$ moves with it, and on Dream it rises steeply (\S\ref{sec:diagnosis}). We therefore predict $\eta_{\text{order}} \gg \eta_{\text{temperature}}$ near the published setting (\S\ref{sec:efficiency}). The vote, however, reads only the peak of $\bar p$: higher $D$ helps the vote only when it lowers $w$ more than $p_\star$, which is the condition of Proposition~\ref{prop:vote}.

\endgroup

\subsection{Training: order-diverse rollouts for GRPO}\label{sec:grpo}

\textsc{GRPO}~\citep{grpo} normalizes rewards within a group of $G$ samples per prompt, and a group whose rewards are all equal contributes zero gradient. Under a nearly deterministic sampler most groups are all-equal, which is why $54$--$90\%$ of steps on \texttt{Dream} carry no gradient (\cref{fig:deadsteps}).

\begin{proposition}
\label{prop:grpo}
Let $J_\lambda(\theta) := \E_{\sigma\sim\pi_\lambda}\E_{y\sim\pth(\cdot\mid q,\sigma)}[R(y)]$, with the order rule treated as part of the environment (as every dLLM policy-gradient method treats its confidence ranking). Then
\begin{equation}
\nabla_\theta J_\lambda = \E_{\sigma\sim\pi_\lambda}\E_{y\sim\pth(\cdot\mid q,\sigma)}\Big[R(y)\sum_i \nabla_\theta \log \pth\big(y_i \mid s_{b(i)}, q\big)\Big],
\label{eq:pg}
\end{equation}
where $b(i)$ denotes the step committing position $i$. This recovers the standard on-policy estimator without importance weights. If $\pth$ is order-consistent, $J_\lambda = J_0$ for all $\lambda$.
\end{proposition}


\ose{} rollouts look off-policy, because the policy never chooses the order, but they are not off-policy in the sense that matters for the estimator: the order is drawn by the environment rather than by $\pth$, and at every step the token is still drawn from $\pth$ itself. What $\lambda$ changes is the objective, $J_\lambda$ in place of $J_0$, and for an order-consistent model the two coincide. Temperature has no such property, since it changes the action distribution (Propositions~\ref{prop:free}--\ref{prop:mi}, Appendix~\ref{app:grpo-grad}, \S\ref{sec:rl}). 


\paragraph{What \ose{} is, end to end.}
\emph{Order-Space Exploration}: draw $N$ completions with Algorithm~\ref{alg:ose} at $\lambda = 1$, canonicalise, and return the majority vote, or the weighted vote of \eqref{eq:span} at small $N$. \emph{Order-Diverse GRPO}: the same sampler for rollouts, uniform credit, no importance weights, deployed at $\lambda = 0$ or with the ensemble. Neither needs a verifier, extra training or a temperature increase, and $N$ draws cost exactly $N$ default-sampler draws.

\section{Experiments}
\label{sec:experiments}

\subsection{Setup}
\label{sec:setup}
We use two models with their own default samplers: \texttt{Dream-v0-Instruct-7B} (entropy order, $T=0.1$, top-p 0.9, top-k 50, $K=L=256$) and \texttt{LLaDA-8B-Instruct} under the d1 protocol (greedy, blocks of 32, $L/2$ steps), which our sampler reproduces token for token before the perturbation. The tasks are \textsc{GSM8K}, \textsc{MATH500}, \textsc{ARC-Challenge}, \textsc{RACE}, \textsc{MMLU} and \textsc{Countdown}. We compare a single draw, self-consistency (majority vote over $N$ draws of the default sampler), \hex{} \citep[block size cycled over $\{8,16,32,64,128\}$, at its own $T=0.9$ and at ours]{DBLP:journals/corr/abs-2510-05040}, and \ose{} at $\lambda=1$ with a majority vote over canonicalised answers. All results use three seeds; compared methods share the random numbers used for token draws, and every confidence interval is a 95\% paired bootstrap over prompts. From the same set of draws we report \emph{single-draw accuracy} (the member error $\Abar$ of Proposition~\ref{prop:profit}, not a vote), \emph{answer diversity} (the Gini--Simpson index over the $N$ answers), \emph{parse rate}, \emph{vote@$N$} and $\pass$. Other details  are in Appendix~\ref{app:setup}.

\subsection{How base models behave across temperature and $\lambda$}
\label{sec:efficiency}

\question{What happens to accuracy and answer diversity when the temperature or $\lambda$ is raised?}

\begin{figure}[t]
\centering
\includegraphics[width=\linewidth]{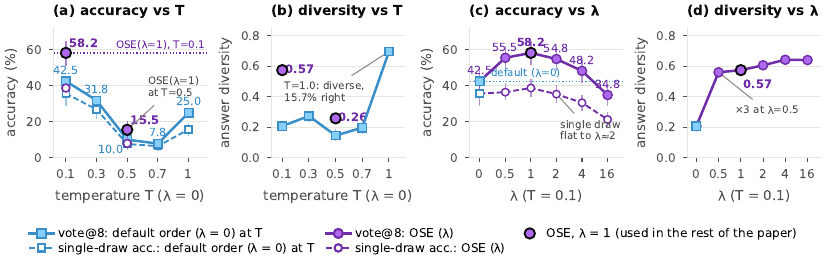}
\vspace{-\baselineskip}
\caption{\texttt{Dream} on \textsc{MATH500} over temperature (\textbf{a-b}, $\lambda=0$) and $\lambda$ (\textbf{c-d}, $T=0.1$): vote@8 (filled), single-draw accuracy (dashed), and answer diversity (200 prompts, 8 draws, 3 seeds, 95\% CIs). LLaDA and other tasks are in Appendix~\ref{app:sweep}.}
\label{fig:temperature}
\end{figure}

\result{The two knobs behave in opposite ways (\cref{fig:temperature}). Raising $T$ costs accuracy before it buys diversity. The single draw falls from 35.6\% to 7.6\% by $T=0.5$, because the padding tail is committed before the reasoning (\S\ref{sec:diagnosis}), and the only temperature with real diversity, $T=1.0$, is right 15.7\% of the time. No $T$ makes the default sampler's vote better than at $T=0.1$ on all the tasks (\cref{tab:m2}). Raising $\lambda$ buys diversity; it triples at $\lambda=0.5$ with the single draw unchanged, vote@8 peaks at $\lambda=1$ (58.2 against 42.5 for the default sampler), and the single draw stays flat until $\lambda\approx 2$. The same shape holds on every Dream task. \ose{} costs accuracy only from $\lambda=2$--$4$ on the generation tasks and never up to $\lambda=16$ on multiple choice, and \rev{on \texttt{LLaDA} it costs no single-draw accuracy either}, although there temperature is usable too (Appendix~\ref{app:sweep}). We also studied whether order diversity still help
once the temperature is raised. We found the two knobs are substitutes, not complements. Once $T$ is raised, \ose{} adds a fraction of what it adds at the default $T$, so they should not be stacked (\cref{tab:temperature}). }

Thus the prediction of \S\ref{sec:aggregate} holds: on \texttt{Dream},
only \ose{}($\lambda$) is in the $\eta=\infty$ regime up to $\lambda\approx 1$--$2$.


\subsection{ \ose{} versus the default sampler}
\label{sec:main}

\question{Fixing the number of draws and the vote, does \ose{} beat reseeding the $\lambda=0$ sampler?}

\begin{figure}[t]
\centering
\includegraphics[width=\linewidth]{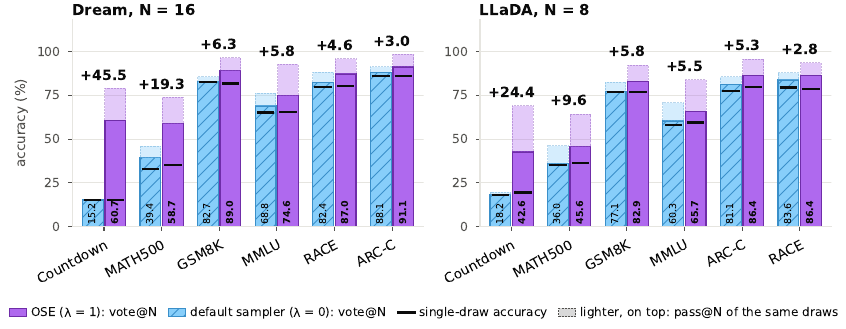}
\vspace{-1.5\baselineskip}
\caption{
\ose{} ($\lambda=1$) outperforms baselines ($\lambda=0$; $T=0.1$ for Dream, $T=0$ for LLaDA) on full test sets (3 seeds). Solid bars denote vote@$N$ (values inset), black dashes mark single-draw accuracy, and lighter top extensions show $\pass$. Paired gains appear above each pair (\cref{tab:main}).
}
\label{fig:main}
\end{figure}

\begin{figure}[t]
\centering
\vspace{-1\baselineskip}
\includegraphics[width=\linewidth]{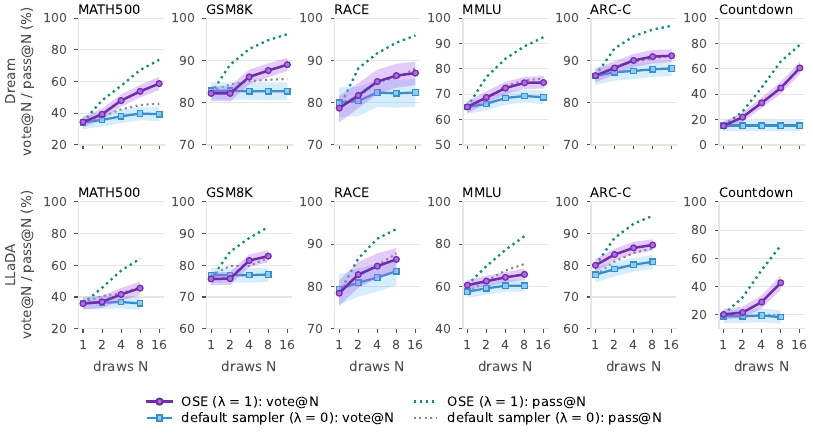}
\vspace{-1.5\baselineskip}
\caption{
Scaling curves for vote@$N$ (solid, 95\% bands) and $\pass$ (dotted) on  test sets. It compares \ose{} ($\lambda=1$) against baselines ($\lambda=0$; $T=0.1$ for Dream, $T=0$ for \texttt{LLaDA}) across \texttt{Dream} (top) and \texttt{LLaDA} (bottom).
}
\label{fig:scaling}
\vspace{-1\baselineskip}
\end{figure}

\result{\ose{} wins on all the tasks for both \texttt{Dream} and \texttt{LLaDA} (Figure~\ref{fig:main}). The gain grows with $N$ without saturating at $N=16$ (Figure~\ref{fig:scaling}). At $N=1$ nothing is lost; the single-draw differences run from $-1.0$ to $+2.3$ (\cref{tab:main}). The $\pass$ ticks show where the gain comes from: the \ose{} pool holds the right answer far more often (\textsc{MATH500} 73.7 vs 46.0), and the vote takes most of that room. 
To determine the optimal aggregation strategy for $N$ draws pool, we compared majority voting against the model's sequence likelihoods. Voting remains definitively superior as we found selecting or weighting candidates by likelihood underperforms the majority vote by 2--11 points (Appendix~\ref{app:selection}).
On Countdown the $\lambda=0$ sampler returns one answer at every $N$, so its vote cannot move at all. Part of \ose's gain here stems from the vote's parsability filter (Appendix~\ref{app:main}). 
}

Sampling the order beats reseeding the token sampler on every task with a checkable answer, on both models, at equal cost per draw.

\subsection{Comparison with \hex}
\label{sec:hex}

\question{\hex~\citep{DBLP:journals/corr/abs-2510-05040} resembles \ose{} in that it uses a vote over draws decoded with different block sizes. How does \ose{} compare and why may it be preferable?}

\begin{figure}[t]
\centering
\includegraphics[width=\linewidth]{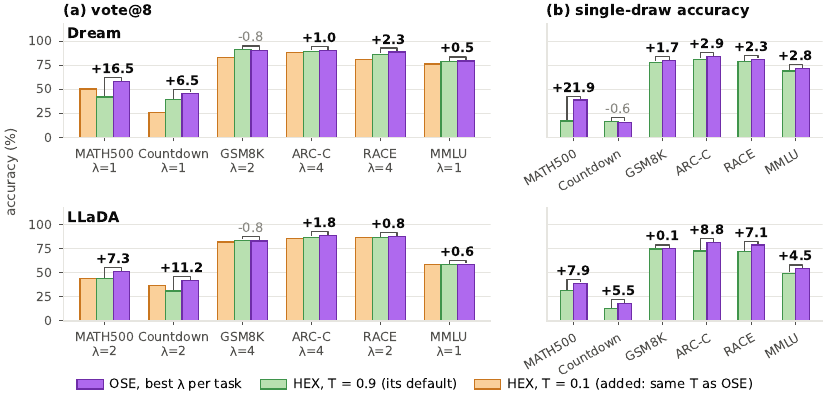}
\vspace{-1.5\baselineskip}
\caption{\ose{} at its best $\lambda$ (under each task) against \hex{} at its default $T=0.9$ and at $T=0.1$, an arm we add so that \hex{} and \ose{} share the token sampler: \textbf{(a)} vote@8 and \textbf{(b)} single-draw accuracy on 200 prompts with three seeds. Numbers: \ose{} minus \hex{}($T=0.9$); all results are in \cref{tab:sweep}.}
\vspace{-1\baselineskip}
\label{fig:hex}
\end{figure}

\result{ We compared \hex{} with $T=0.9$ as its own setting and $T=0.1$ to be matched with our temperature which gives \hex{} the same token sampler as \ose{}. So that any difference left between the two is due to the order axis alone (block cycling against the Plackett--Luce perturbation) and not to the temperature.
The results show \ose{} never loses to \hex{} (Figure~\ref{fig:hex}), with strong gains when generation is long or the answer format is brittle, \textsc{MATH500} and \textsc{Countdown} on both models, by 6.5 to 16.5 points, and ties \hex{} on the other tasks, where every difference is within 2.3 points. Two facts explain this. \hex's diversity comes from its temperature, not from its block schedule, at $T=0.1$ it is never ahead of \ose{} (Figure~\ref{fig:hex}a). This makes \hex{} less accurate than the \ose{} (Figure~\ref{fig:hex}b). On short tasks the vote closes the gap, not on \textsc{MATH500} and \textsc{Countdown} because the right answer has left the pool. The same occurs at $N=16$ (Figure~\ref{tab:fullhex}).}

\begin{revblock}
\paragraph{Block decoding with a tuned temperature.} \hex's block schedule protects against the early end-of-text commit, so we also ran a fixed block size (32 or 64) with the temperature tuned per task, $T \in \{0.1, 0.3, 0.5, 0.7, 0.9, 1.0\}$ (Appendix~\ref{app:blockgrid}). With the best block size and temperature for each task, this baseline reaches $-0.7$ to $+8.5$ vote@8 points over \ose{}, the most on \textsc{Countdown}, where blocks also fix the answer format. It is a strong baseline, but it needs a per-task search. The best $T$ ranges from $0.3$ (RACE) to $0.9$ (MMLU), and a wrong one is costly on long generation (\textsc{MATH500} at $T = 0.9$: vote $45.0$ and single draw $19.1$, against $58.2$ and $38.7$ for \ose{}). At the default $T = 0.1$, blocks alone add almost no diversity ($0.04$--$0.18$), so this baseline gets its diversity from the temperature. \ose{} reaches its vote with $\lambda = 1$, fixed in advance, at the default temperature.
\end{revblock}

\paragraph{Why \ose{} rather than \hex.} The ties are not a draw between two equal methods. \emph{(i) Cost.} An \ose{} draw costs what a default draw costs; a \hex{} draw is 3--3.5$\times$ slower on Dream in our implementation of its block decoding (Appendix~\ref{app:cost}). At equal wall-clock, \ose{} gets three draws for each \hex{} draw. \emph{(ii) Members.} \ose{} members are as good as the default sampler's, \hex{} members are worse (by 22 points on Dream MATH500, panel b), so \ose{} works at $N=1$, its pass@$N$ is higher, and its vote keeps rising with $N$; \hex{} needs the vote to get back to where it started. \emph{(iii) One knob, no temperature.} \hex{} depends on $T=0.9$, the knob that \S\ref{sec:efficiency} shows breaks Dream; \ose{} has one parameter, keeps the default temperature, and $\lambda=1$ works on every task. \emph{(iv) Where it matters.} The wins are on the tasks with headroom (long generation); the ties are on tasks whose vote@8 is already 87--91\% for both methods. \emph{(v) The same draws train the model.} \ose{} rollouts feed GRPO without importance weights (\S\ref{sec:rl}); a block-size ensemble has no such use.

Therefore one per-task constant $\lambda$ can beat the block-schedule ensemble at lower cost per draw. On \texttt{LLaDA}, whose sampler tolerates temperature, a tuned temperature is also competitive (Appendix~\ref{app:llada_gen}).


\subsection{\ose{} rollouts revive GRPO}
\label{sec:rl}

\question{\textsc{GRPO} learns only from groups whose rollouts disagree on the reward, which is not the case at \texttt{Dream}'s default where most groups agree. Do \ose{} rollouts fix this? At what cost?}

\begin{figure}[t]
\centering
\includegraphics[width=\linewidth]{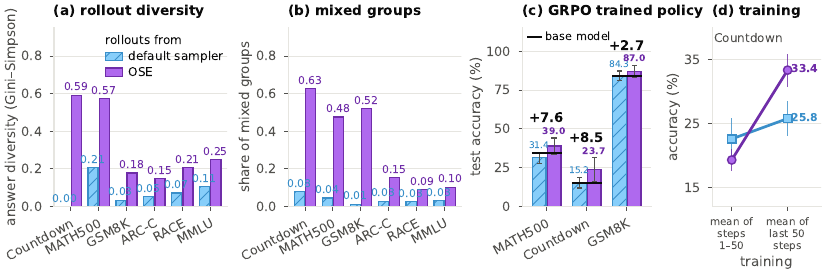}
\vspace{-1.5\baselineskip}
\caption{\textsc{GRPO} on \texttt{Dream} with default-sampler ($\lambda=0$) vs. \ose{}($\lambda=1$) rollouts, $T=0.1$.
\textbf{(a)} 8-rollout group answer diversity.
\textbf{(b)} Share of mixed groups (not all rewards equal; the only ones with a gradient).
\textbf{(c)} Test accuracy of the trained policies, decoded with the default sampler; dash is base model; numbers show the paired gain.
\textbf{(d)} \textsc{Countdown}: accuracy of the training rollouts, averaged over the first and over the last 50 steps.
Means over seeds, 95\% CIs.}
\label{fig:grpo}
\vspace{-1\baselineskip}
\end{figure}

\result{\cref{fig:grpo} shows \ose{} can do so at no cost in reward. With default-sampling, a group is nearly always unanimous, with answer diversity 0.00--0.21 but only 1--9\% of groups mixed, thus very few steps carry gradient (\cref{fig:deadsteps}). \ose{} rollouts raise the mixed share to up to 36--64\% on the generation tasks, removing this ineffectiveness. Higher rollout temperatures meanwhile mix groups but harm rollouts; at $T=0.7$, 84\% of groups are mixed, but accuracy has collapsed.}

Our first note here is that extra disagreement is not harmful. A mixed group contains, by definition, at least one rollout with positive reward, so every group that \ose{} revives is a group with a correct rollout in it. \ose{} changes where the correct rollouts sit, not how many there are; \ose{} leaves the mean reward per rollout, the single-draw accuracy, unchanged (\cref{tab:main}) but spreads them over more prompts. The share of groups with at least one correct rollout thus rises (\cref{tab:m6}), with each now carrying a gradient. Next, the rollouts are on-policy for $J_\lambda$, because the order is drawn by the environment and every token by $\pth$ (\S\ref{sec:grpo}); the only question is whether a policy trained under $J_\lambda$ is better under the default decoding, $J_0$. \cref{fig:grpo}c shows the policies trained on \ose{} rollouts are decoded with the default sampler with noticeable gain. Furthermore, with \ose{}, \textsc{MATH500} and \textsc{Countdown} training rollout accuracy rises by 12--14 points, compared to at most 3 with default-sampler rollouts, with the trained policies are better on test prompts when decoded with the default sampler (Figure~\ref{fig:grpo}c), showing the importance of live gradients.

\begin{revblock}
\section{Limitations}
OSE helps most when the default sampler is near-deterministic, as deployed for Dream, LLaDA and Stable-DiffCoder, where $\lambda=1$ works throughout; when the default is already stochastic and near the ceiling (LLaDA 2.0-mini), OSE and temperature are substitutes, both gain little, and a smaller $\lambda$ (0.5) is needed; the vote leaves a large gap to pass\@N (selection is open); RL gains appear only on tasks with headroom and do not transfer to HumanEval; the cost bound is qualitative.
\end{revblock}

\section{Conclusion}
\label{sec:conclusion}

The sampler driving \textsc{Dream}'s reported accuracy is nearly deterministic and strictly left-to-right, rendering self-consistency ineffective and \rev{its coupled} temperature destructive.
Commit order is an exploration axis that dLLMs have and autoregressive models do not. \rev{It is distribution-preserving for an order-consistent model}, and for a real model its cost \rev{goes to zero with} the mutual information between order and answer.
\ose{} uses it with a one-parameter Plackett--Luce perturbation of the sampler's own ranking and a majority vote. 
This gives verifier-free test-time scaling that never loses to the block-schedule ensemble \hex{}. It beats \hex{} where generation is long and acts as a substitute for temperature. \ose{} revives dead GRPO groups with a held-out gain where the base model has room to learn. An \ose{} draw costs exactly what a $\lambda=0$ draw costs, the same forward passes with a different commit set (3.1\,s per rollout on Dream at batch 64; Appendix~\ref{app:cost}), while a \hex{} draw is 3--3.5$\times$ slower.

\clearpage

\section*{AI use statement}

In this work, we used generative AI tools to help interpret results, develop conceptual frameworks, formulate mathematical claims, provide key ingredients for proofs, assist in writing proofs, give feedback on the research methodology and experiments, and help implement the method and its evaluations. We also used them to edit the paper for readability, identify relevant literature, and polish figures. We did not use them to generate synthetic datasets, translate, analyze qualitative or thematic data, or clean and reformat datasets; these uses do not apply to this work. We have reviewed all AI-assisted work, and we take responsibility for the final content of this paper, including all text, claims and artifacts produced with the aid of generative AI.

\section*{Ethics statement}

This work studies a decoding method and a rollout sampler for existing open-weight masked diffusion language models (Dream and LLaDA). It uses only public benchmark datasets (GSM8K, MATH500, ARC-Challenge, RACE, MMLU and Countdown), involves no human subjects and no personal data, and trains no new base model. \ose{} changes only the order in which a model fills its output; it does not change the model's weights at inference time or add new capabilities, so it carries the same risks and limitations as the underlying models, including their potential to produce incorrect or biased text. The method makes test-time scaling cheaper for diffusion LMs, which can lower the compute cost of reaching a given accuracy. We see no specific ethical concern beyond those that apply to language models in general.




\section*{Reproducibility statement}



To ensure reproducibility, the Appendix provides comprehensive proofs and detailed empirical results. Furthermore, we will open-source our codebase to facilitate future research.


\subsubsection*{Acknowledgments}

Maryam Hashemzadeh was supported by a grant from the Fonds de recherche du Québec (FRQNT). Jerry Huang was supported by the NSERC Canada Graduate Scholarships - Doctoral program. Sarath Chandar is supported by the Canada CIFAR AI Chairs program, the Canada Research Chair in Lifelong Machine Learning, and a NSERC Discovery Grant. This research was enabled in part by compute resources provided by Mila (\url{mila.quebec}) and the Digital Research Alliance of Canada (\url{www.alliancecan.ca}).

\bibliography{iclr2027_conference}
\bibliographystyle{iclr2027_conference}

\clearpage
\appendix

\section{Related Work}
\label{sec:related}


\paragraph{Samplers for masked diffusion LMs.}
Masked diffusion language models \citep{simplifiedmd-neurips2024, simplemdlm-neurips2024, radd-iclr2025, llada-neurips2025, dream7b} fill a masked canvas over many steps, and the sampler decides which positions to fill next. \citet{DBLP:conf/icml/KimSKKC25} show that a confidence-based order avoids hard infilling subproblems and beats a random order; we compare against the confidence sampler people actually run and find that it is left-to-right. \citet{DBLP:conf/nips/Ben-HamuGSNK25} note that an exact denoiser gives the same distribution under any order (our Proposition~\ref{prop:free}) and use entropy bounds to unmask faster. Other work picks or learns a single better order, for accuracy or for speed: reward-weighted sampling \citep{DBLP:conf/emnlp/GwakJPPPHC25}, path planning \citep{DBLP:journals/corr/abs-2502-03540}, NI sampling \citep{liu2026ni}, attention-based samplers \citep{DBLP:journals/corr/abs-2604-08564}, learned unmasking orders \citep{DBLP:journals/corr/abs-2602-09501}, and any-order training \citep{sahoo2026esoteric}. All of these choose \emph{one} order. \ose{} keeps the sampler's own order as the centre and samples a distribution around it, so that $N$ draws differ.

\paragraph{Test-time scaling for dLLMs.}
Self-consistency \citep{DBLP:conf/iclr/0002WSLCNCZ23} votes over samples that differ because of token temperature. For dLLMs, \hex{} \citep{DBLP:journals/corr/abs-2510-05040} votes over draws decoded with different block sizes at $T=0.9$; prefix-denoising consistency \citep{DBLP:journals/corr/abs-2608-25311} regenerates from a kept prefix and votes; temporal self-consistency \citep{DBLP:journals/corr/abs-2508-09138} votes over the intermediate steps of one trajectory; and OTS \citep{shen2026ots} runs a beam search over order and tokens with likelihood selection. None of these analyses why the default sampler is deterministic, or separates the order axis from the temperature axis. \ose{} does both: its draws differ only in order, its members are as accurate as the default sampler, and it compares against \hex{} at both temperatures with $\pass$ (\S\ref{sec:hex}). Its likelihood results (Appendix~\ref{app:selection}) agree with OTS, where likelihood selection does not beat a small vote.

\paragraph{Reinforcement learning for dLLMs.}
d1 \citep{DBLP:conf/nips/ZhaoGZG25}, wd1 \citep{DBLP:journals/corr/abs-2507-08838} and TraceRL \citep{DBLP:journals/corr/abs-2509-06949} train dLLMs with group-based objectives such as GRPO \citep{grpo}. For autoregressive models, groups with equal rewards are handled by dynamic sampling, which drops them and samples more prompts \citep{DBLP:conf/nips/YuZZYZYDFLLLLLL25}. \ose{} instead makes the groups mixed at the source, at the default rollout temperature, and Proposition~\ref{prop:grpo} shows why no importance correction is needed. 
\rev{Mask-aware policy gradients~\citep{raajesh2026mapg} model the unmasking order as part of the policy, with position log-probabilities from a softmax over unmasking scores, and add the order term to the policy gradient; our Proposition~\ref{prop:grpo} is the order-as-environment estimator, so the two are complementary. Position temperature~\citep{olausson2026twotemps} samples the unmasking position from a softmax over confidence scores and uses these draws as GRPO rollouts on LLaDA, at token temperature $0.8$ with blocks; \ose{} perturbs ranks rather than scores and works at the default temperature, where a softmax over scores is global (Appendix~\ref{app:ablation}).}
\rev{To our knowledge, no prior work samples commit orders at the default token temperature for ensembling, or uses order diversity to make label-free RL work.}

\section{Diagnosis details (Dream, default sampler)}
\label{app:diagnosis}

\subsection{The ties}
\begin{table}[h]
\centering\small
\caption{Masked positions tied at the top confidence score, GSM8K, 256-token canvas (mean over prompts). Under top-p 0.9 at temperature 0.1 the nucleus usually holds one token, so the entropy is exactly 0.}
\label{tab:ties}
\begin{tabular}{lccccccc}
\toprule
step (of 256) & 0 & 25 & 50 & 100 & 150 & 200 & 250 \\
\midrule
masked positions & 256 & 232 & 207 & 157 & 107 & 57 & 7 \\
tied at the top score & 248.3 & 157.3 & 161.7 & 137.7 & 99.8 & 55.3 & 7.0 \\
\bottomrule
\end{tabular}
\end{table}

CUDA \texttt{torch.topk} returns the lowest index among ties. \cref{tab:ltrlam} gives the realised-order statistics for the default sampler, for \ose{} at three values of $\lambda$ and for uniform random order; the ``content'' statistics that exclude the end-of-text tail are 97.2\% leftmost / Spearman 1.000 for the default sampler, 62.1\% / 0.999 at $\lambda=1$, 23.0\% / 0.982 at $\lambda=4$, 8.9\% / 0.76 at $\lambda=16$, 6.3\% / 0.27 at $\lambda=64$ and 5.4\% / 0.007 for uniform random order.

\begin{table}[h]
\centering\small
\caption{Realised order and single-draw accuracy on GSM8K and  Dream as $\lambda$ grows: the graded version of \cref{tab:ltr}.}
\label{tab:ltrlam}
\begin{tabular}{lccc}
\toprule
order rule & leftmost commits & Spearman(step, position) & accuracy \\
\midrule
entropy (Dream default; $\lambda=0$) & 98.1\% & 1.000 & 82.7 \\
\ose, $\lambda=1$ & 62.5\% & 1.000 & 81.7 \\
\ose, $\lambda=4$ & 22.7\% & 0.995 & 73.9 \\
\ose, $\lambda=16$ & 7.4\% & 0.93 & 55.1 \\
uniform random ($\lambda\to\infty$) & 2.6\% & 0.00 & 38.5 \\
\bottomrule
\end{tabular}
\end{table}

\subsection{What varies between draws of the default sampler}
\begin{table}[h]
\centering\small
\caption{Share of prompts with identical output.}
\label{tab:identity}
\begin{tabular}{lcc}
\toprule
task & seed 0 vs seed 1, same (prompt, draw) & within seed 0, draw 0 vs draw 1 \\
\midrule
GSM8K & 90.8\% & 62.3\% \\
MATH500 & 98.2\% & 66.0\% \\
Countdown & 97.2\% & 96.5\% \\
ARC-C & 99.7\% & 53.5\% \\
RACE & 97.1\% & 78.6\% \\
\bottomrule
\end{tabular}
\end{table}

Changing the seed barely changes the output; changing the batch a prompt is decoded in does (padding length and bf16 arithmetic flip near-ties). Consequences: (1) the default sampler's vote gains on ARC-C (86.3 $\rightarrow$ 88.1 at $N=16$), RACE (80.0 $\rightarrow$ 82.4), MATH500 (34.2 $\rightarrow$ 39.4) and MMLU (65.5 $\rightarrow$ 70.6) come entirely from batch noise, and it gains nothing on GSM8K (82.8 $\rightarrow$ 82.7) or Countdown (15.2); (2) the $\lambda=0$ seeds are nearly the same data, so its CIs overstate independence, while \ose{} runs are genuinely seeded; (3) a $\lambda=0$ run that decoded every prompt in the same batch would be exactly deterministic; the measured sampler is what a practitioner gets, and we compare against it.

\subsection{Temperature}
\begin{table}[h]
\centering\small
\caption{Dream at raised $T$ ($\lambda=0$), 200 prompts, 8 draws, three seeds. It shows parse rate, content tokens per draw (ARC-C) and vote@8. Single-draw accuracy and answer diversity of the same methods are in \cref{tab:m2}.}
\label{tab:tempgrid}
\resizebox{\linewidth}{!}{
\begin{tabular}{lccccc}
\toprule
$T$ & GSM8K parse & MATH500 parse & ARC-C content tokens & GSM8K vote@8 & MATH500 vote@8 \\
\midrule
0.1 (default) & 100\% & 77\% & 223 & 80.5 & 42.5 \\
0.3 & 98\% & 67\% & 177 & 76.5 & 31.8 \\
0.5 & 75\% & 29\% & 39 & 38.8 & 10.0 \\
0.7 & 45\% & 30\% & 9 & 24.8 & 7.8 \\
1.0 & 81\% & 76\% & 27 & 55.8 & 25.0 \\
\ose{} $\lambda=1$, $T=0.1$ & 100\% & 80\% & 217 & \textbf{87.8} & \textbf{58.2} \\
\bottomrule
\end{tabular}}
\end{table}

Temperature 0.5--0.7 is the worst region; the partial recovery at $T=1.0$ is real in the data and not explained. Block decoding partly protects short-answer tasks. With \hex's block schedule at $T=0.9$ the single draw is 76.8\% on GSM8K (23.7\% unblocked at $T=0.7$) but 14.5\% on MATH500.

\subsection{The multiple-choice anomaly}
\label{app:mcanomaly}
On ARC-C, RACE and MMLU, Dream at $T=1.0$ emits a short answer (27 content tokens vs 223 at $T=0.1$) that still contains the option letter, and its single-draw accuracy is \emph{above} the $T=0.1$ setting (ARC-C 85.8, RACE 87.6, MMLU 69.1 on 200 prompts) with low diversity (0.120, 0.072, 0.237). 

\subsection{Confidence rules without tempering}
\citet{DBLP:conf/icml/KimSKKC25} propose top-probability and top-margin ordering on the untempered distribution. On Dream these rules are strongly anti-left-to-right (Spearman $-0.93$). The highest-probability positions are the end-of-text tail, which is committed first, and 61--68\% of outputs are empty (accuracy 23.9 / 25.0 on GSM8K). Dream's own order-softening knob, \texttt{alg\_temp}, samples uniformly among tied positions, which again includes the tail. 
\hex{} reports the same tail-first collapse for LLaDA under top-$k$ margin (55.5\% of runs). Any order perturbation that lets the most confident positions win first commits the length before the content. The rank-based perturbation \eqref{eq:pl} avoids this because the tail's ranks are large.

\subsection{The tag-prompt stress case}
Under a prompt that requires \texttt{<reasoning>} and \texttt{<answer>} tags, Dream writes the opening tag and then commits the entire padding tail at once, giving an empty output on 41.8\% of prompts and 27.7\% accuracy against 82.7\% under the default sampler. A perfectly stable, confidently committed length decision destroys 55 points. We use this regime only as a stress test.

\subsection{LLaDA}
\label{app:llada}
Our LLaDA sampler reproduces d1's \texttt{generate} token for token on 8 GSM8K prompts before the order perturbation and common-random-number token draws are added (4 CPU tests and a GPU parity job). LLaDA's default sampler attends to left padding, so its output depends on batch composition: draws 0 and 1 differ on 655 of 1,319 GSM8K prompts, while draw 0 of two different seeds is identical on all 1,319 with the same batches. Its self-consistency is therefore measured from real draws (\cref{tab:perN}). With block decoding LLaDA tolerates temperature. On GSM8K, $T=0.9$ with block 32, it gives single draw 75.4 (vs 76.8 at $T=0$) and vote 82.5 / 83.6 / 85.0 at $N=4/8/16$ (pass@16 94.4).

\section{Proofs}
\label{app:proofs}

\subsection{Gumbel-top-\texorpdfstring{$k$}{k} and the noise form}\label{app:gumbel}
 
\begin{lemma}\citep{DBLP:conf/icml/KoolHW19} \label{lem:gumbel}
Let $a_1, \dots, a_m$ be real numbers and $g_1, \dots, g_m$ independent
$\Gumbel(0,1)$ variables. Sort the positions by $a_i + g_i$, largest
first. The first $n$ positions are a Plackett--Luce draw of size $n$
with weights $w_i = \exp(a_i)$.
\end{lemma}
 
\begin{proof}
If $g \sim \Gumbel(0,1)$ then $e^{-g} \sim \mathrm{Exp}(1)$, so
$E_i := e^{-(a_i + g_i)}$ is exponential with rate $w_i = e^{a_i}$, and
the $E_i$ are independent. Sorting $a_i + g_i$ largest first is the
same as sorting $E_i$ smallest first, that is, the order in which $m$
independent exponential clocks with rates $w_1, \dots, w_m$ ring. The
first clock to ring is clock $i$ with probability $w_i / \sum_l w_l$.
By the memory less property, once a clock has rung the others start
afresh, so the next to ring is clock $l$ with probability
$w_l / \sum_{l' \text{ remaining}} w_{l'}$. Repeating this $n$ times is
exactly a Plackett--Luce draw of size $n$.
\end{proof}
 
\paragraph{Noise form.}
\ose{} commits the $n_k$ positions with the largest value of
\begin{equation}
  -\rank_i + \lambda\, g_i ,
  \qquad g_i \sim \Gumbel(0,1) .
  \label{eq:noise}
\end{equation}
Take $a_i = -\rank_i/\lambda$ with $\lambda > 0$. Multiplying every
value $a_i + g_i$ by the same positive number $\lambda$ does not change
their order, so the top $n_k$ of $-\rank_i/\lambda + g_i$ are the top
$n_k$ of $-\rank_i + \lambda\, g_i$. Hence \eqref{eq:noise} samples
from \eqref{eq:pl}. At $\lambda = 0$, \eqref{eq:noise} has no noise and
returns ranks $1, \dots, n_k$, which is the published commit set. In
code, Gumbel noise is drawn as $g = -\log(-\log u)$ with $u$ uniform on
$(0,1)$; form \eqref{eq:noise} needs no division by $\lambda$ and so
needs no special case at $\lambda = 0$.

\subsection{Law of the chosen rank}\label{app:ranklaw}
 
Consider one draw from $m$ masked positions and write
$\gamma = e^{-1/\lambda}$, so that rank $r$ has weight $\gamma^{\,r}$.
With the geometric sum
$\sum_{j=1}^{m} \gamma^{\,j} = \gamma\,(1 - \gamma^{m})/(1 - \gamma)$,
\begin{equation}
  P(\rank = r)
  = \frac{\gamma^{\,r}}{\sum_{j=1}^{m} \gamma^{\,j}}
  = \frac{(1-\gamma)\,\gamma^{\,r-1}}{1 - \gamma^{m}},
  \qquad r = 1, \dots, m.
  \label{eq:ranklaw}
\end{equation}
Four consequences:
\begin{enumerate}[label=(\alph*), leftmargin=2em]
\item $P(\rank = 1) = (1-\gamma)/(1-\gamma^{m})$, which tends to
  $1 - e^{-1/\lambda}$ as $m \to \infty$.
\item $P(\rank > r) = (\gamma^{\,r} - \gamma^{m})/(1 - \gamma^{m})
  \le \gamma^{\,r} = e^{-r/\lambda}$.
\item For large $m$ the mean rank is
  $1/(1-\gamma) = \lambda + \tfrac12 + \tfrac{1}{12\lambda} + O(\lambda^{-3})$.
\item With several draws per step, the $j$-th draw satisfies
  $P(\rank > r) \le \gamma^{\,r+1-j}/(1-\gamma)$. The weight beyond rank
  $r$ is at most $\gamma^{\,r+1}/(1-\gamma)$, and the total remaining
  weight is at least the weight of the best remaining position, whose
  rank is at most $j$.
\end{enumerate}
 
\begin{table}[h]
\centering
\begin{tabular}{lrrrrr}
\toprule
$\lambda$ & 0.5 & 1 & 2 & 4 & 16 \\
\midrule
$P(\rank = 1)$   & 86.5\% & 63.2\% & 39.3\% & 22.1\% & 6.1\% \\
mean rank        & 1.16   & 1.58   & 2.54   & 4.52   & 16.5  \\
$P(\rank > 4)$   & 0.03\% & 1.8\%  & 13.5\% & 36.8\% & 77.9\% \\
\bottomrule
\end{tabular}
\caption{Consequences of \eqref{eq:ranklaw} for one draw per step and
large $m$.}
\label{tab:ranklaw}
\end{table}
 
\subsection{Predicted leftmost-commit share}\label{app:leftmost}
 
Assume (i) one commit per step, so that the number of masked positions
runs through $L, L-1, \dots, 1$, and (ii) rank~1 is the leftmost masked
position. By \eqref{eq:ranklaw}(a), the expected share of commits that
land on the leftmost masked position is
\begin{equation}
  F(\lambda, L) = \frac{1}{L} \sum_{m=1}^{L} \frac{1-\gamma}{1-\gamma^{m}} .
  \label{eq:leftmost}
\end{equation}
$F \to 1$ as $\lambda \to 0$, and $F \to H_L/L$ as
$\lambda \to \infty$, where $H_L = 1 + \tfrac12 + \dots + \tfrac1L$;
the second limit is the value for a uniformly random order. For
$L = 256$:
 
\begin{table}[h]
\centering
\begin{tabular}{lrrrrr}
\toprule
 & $\lambda = 1$ & $\lambda = 4$ & $\lambda = 16$ & $\lambda = 64$ & uniform \\
\midrule
predicted, $F(\lambda, 256)$   & 63.4\% & 22.8\% & 7.3\% & 3.4\% & 2.4\% \\
measured (Table~1, ``all'')    & 62.5\% & 22.7\% & 7.4\% & 3.5\% & 2.6\% \\
\bottomrule
\end{tabular}
\caption{Leftmost-commit share on GSM8K. It shows closed form
\eqref{eq:leftmost} against the measurement of \ref{tab:ltr}.}
\label{tab:leftmost}
\end{table}
 
\noindent
Assumption (ii) holds in 98.1\% of steps under the default sampler
(Table~1). At small $\lambda$ this scales the prediction
($0.981 \times 63.4 = 62.2$ at $\lambda = 1$); at large $\lambda$ the
draw is nearly uniform and the assumption no longer matters.

\paragraph{Why ranks and not scores.}
The usual way to soften a confidence sampler is to sample positions
from a softmax over the scores; Dream's \texttt{alg\_temp} is a knob of
this kind. Under the published settings it fails because of the ties
of \S\ref{sec:diagnosis}. At step~0, 248 of the 256 positions have exactly the same
score, so a softmax over scores gives all of them the same probability
at every softmax temperature above zero, and this includes the padding
tail. The tail is then filled early, the output length is fixed before
the reasoning is written, and the output collapses (\S\ref{sec:diagnosis}). There is also no setting in between: the sampler jumps from ``leftmost first''
at zero to ``uniform over the tied positions'' at any positive value.
Ranks avoid both problems. Ties are broken before the perturbation, so
every position has its own place in the list, and its weight depends
only on that place. At $\lambda = 1$ a padding position more than 100
places down the list is reached with probability at most $e^{-100}$
per step; it is filled after the content to its left, as in the
published sampler.

\subsection{The exact sampling process}\label{app:process}

The ranking at step $k$ is computed from the canvas $s_k$, so the
sampler cannot draw the whole order first. It draws $C_1$, then the
tokens in $C_1$, then $C_2$, and so on.
Below is the exact output distribution of this
process. It equals the mixture \eqref{eq:member} whenever the ranking depends only on which positions are masked, and not on the tokens already revealed. For Dream under the default settings this is
nearly true, because the ranking is decided almost entirely by
position (\S\ref{sec:diagnosis}), and we use form \eqref{eq:member} in the analysis.

The sampler alternates two moves. It draws
$C_k \sim \pi_\lambda(\cdot \mid s_k, q)$, the Plackett--Luce draw on
the ranking computed from $s_k$; then it draws
$y_i \sim p_\theta(\cdot \mid s_k, q)$ for every $i \in C_k$. The joint
probability of an output and an order is
\begin{equation}
  P_\lambda(y, \sigma \mid q)
  = \prod_{k=1}^{K}
    \Big[\, \pi_\lambda(C_k \mid s_k, q)
    \prod_{i \in C_k} p_\theta(y_i \mid s_k, q) \Big],
  \label{eq:joint}
\end{equation}
and the output distribution is
$p_\lambda(y \mid q) = \sum_\sigma P_\lambda(y, \sigma \mid q)$.
 
\begin{lemma}\label{lem:mixture}
If $\pi_\lambda(C_k \mid s_k, q)$ depends on $s_k$ only through the set
of masked positions, then $p_\lambda$ equals the mixture
\eqref{eq:member}.
\end{lemma}
 
\begin{proof}
Under the assumption, the masked set at step $k$ is determined by
$C_1, \dots, C_{k-1}$, so the first factors in \eqref{eq:joint}
multiply to a probability $\pi_\lambda(\sigma)$ that does not involve
$y$. The second factors multiply to $p_\theta(y \mid q, \sigma)$ by
\eqref{eq:member}. Summing over $\sigma$ gives
$\sum_\sigma \pi_\lambda(\sigma)\, p_\theta(y \mid q, \sigma)$, which
is \eqref{eq:member}.
\end{proof}

\subsection{One commit per step, and what changes with parallel
commits}\label{app:parallel}
 
\begin{lemma}\label{lem:chain}
Assume $n_k = 1$ at every step. Assume the token distributions are the
conditionals of one joint distribution $P(\cdot \mid q)$:
$p_\theta(y_i \mid s, q) = P(y_i \mid y_U, q)$ for every canvas $s$
with revealed set $U$ and revealed tokens $y_U$. Assume also that the
rule that picks the next position may use the canvas and its own
random noise, but not the token about to be drawn (this holds for the
entropy ranking and for \eqref{eq:noise}). Then the output of the
sampler has distribution $P(\cdot \mid q)$. This covers every fixed
order, the default sampler, and OSE at every $\lambda$, including
the step-by-step process of Appendix~\ref{app:process}.
\end{lemma}
 
\begin{proof}
Fix $y$. A run of the sampler is a path $(i_1, \dots, i_L)$ of filled
positions. The probability of this path together with output $y$ is
\[
  \prod_{k=1}^{L} \pi(i_k \mid s_k)\; P\big(y_{i_k} \mid y_{U_k}, q\big),
\]
where $U_k = \{i_1, \dots, i_{k-1}\}$. By the chain rule the $P$
factors multiply to $P(y \mid q)$ for every path, so the probability
is $P(y \mid q) \prod_k \pi(i_k \mid s_k)$. For fixed $y$ the factors
$\pi(i_k \mid s_k)$ define a probability distribution over paths,
because each step picks the next position given a canvas that $y$ and
the earlier picks determine. So they sum to $1$ over all paths, and
the probability of output $y$ is $P(y \mid q)$.
\end{proof}
 

\subsection{Tempered conditionals are not order-consistent}\label{app:tempered}
 
\begin{example}\label{ex:tempered}
Let $P$ on $(y_1, y_2) \in \{0,1\}^2$ have
$P(0,0) = 0.35$, $P(0,1) = 0.25$, $P(1,0) = 0$, $P(1,1) = 0.40$, and
decode greedily ($T \to 0$) from the exact conditionals.
Order $(1,2)$: $P(y_1 = 0) = 0.60$, so $y_1 = 0$;
$P(y_2 = 0 \mid y_1 = 0) = 0.58$, so $y_2 = 0$.
Order $(2,1)$: $P(y_2 = 1) = 0.65$, so $y_2 = 1$;
$P(y_1 = 1 \mid y_2 = 1) = 0.62$, so $y_1 = 1$.
The two orders return $(0,0)$ and $(1,1)$ with certainty; at
$T = 0.1$ they return them with probability $0.95$ and $0.99$.
So the tempered conditionals of an exact model are not the
conditionals of any joint: $\iota_\lambda > 0$ for every
$\lambda > 0$, and the mixture over orders is more diverse than any
one member.
\end{example}

\subsection{Proofs for \texorpdfstring{\S\ref{sec:free}}{Section 5.2}}\label{app:freeproofs}

Parallel commits affect only MATH500 among our Dream runs ($n_k = 2$), where \S\ref{sec:main} measures no single-draw cost at $\lambda = 1$; every other run uses $n_k = 1$.

\begin{proof}[Proof of Proposition~\ref{prop:free}]
\emph{Order.} Every member of the mixture \eqref{eq:member} equals $P$, so their average does too. Lemma~\ref{lem:chain} extends this to the interleaved sampler of Remark~\ref{rem:parallel}, in which the order and the tokens are drawn in turn. \emph{Temperature.} $p^{(T)}(x) = p(x)$ on the support means that $p(x)^{1/T - 1}$ is constant there, so $p$ is constant on its support.
\end{proof}

\begin{proof}[Proof of Proposition~\ref{prop:mi}]
For bounded $R$, $|\E_p R - \E_{p'} R|  \le \|R\|_\infty \sqrt{2 \KL(p \| p')}$ by Pinsker's inequality. For the first bound take $p = p_\theta(\cdot \mid q, \sigma)$ and $p' = p_\lambda$, average over $\sigma$, and apply Jensen's inequality to the concave square root, which gives $\E_\sigma \sqrt{2\,\KL(\cdot)} \le \sqrt{2\, \E_\sigma \KL(\cdot)} = \sqrt{2\,\iota_\lambda(q)}$. For the second take $p = p_0$, the member at $\lambda = 0$.
\end{proof}

\noindent
The identity $\iota_\lambda(q) = I_\lambda(\sigma; y \mid q)$ in \eqref{eq:iota} is the standard variational form of the mutual information: for a mixture $p_\lambda = \E_\sigma[p_\theta(\cdot \mid q, \sigma)]$, the average $\KL$ of the components from the mixture is the information that $\sigma$ carries about $y$.

\subsection{Aggregation: the ambiguity decomposition in full}\label{app:aggregation}

Let $a$ range over the possible canonicalised answers to a prompt, let $a_\star$ be the correct one, let $e_a$ be the one-hot vector with a $1$ at answer $a$, and write $e_\star := e_{a_\star}$. Take $N$ draws with answers $a_1, \dots, a_N$ and let $\bar p = \frac1N \sum_n e_{a_n}$ be their answer distribution, so that $\bar p(a)$ is the fraction of draws that answered $a$; the plurality vote is its peak. For squared error the ambiguity decomposition \citep{krogh1995neural} is an identity:
\begin{equation}
  \underbrace{\|\bar p - e_\star\|^2}_{\text{aggregate error}}
  \;=\;
  \underbrace{\tfrac1N \textstyle\sum_n \|e_{a_n} - e_\star\|^2}_{\bar A,\ \text{average member error}}
  \;-\;
  \underbrace{\tfrac1N \textstyle\sum_n \|e_{a_n} - \bar p\|^2}_{D,\ \text{diversity}} ,
  \label{eq:ambiguity}
\end{equation}
with $\bar A = 2\,(1 - \text{single-draw accuracy})$ and $D = 1 - \sum_a \bar p(a)^2$, the Gini--Simpson index. To study a perturbation parameter $\rho$ ($\lambda$ for order, $T$ for temperature), let $\bar p_\rho(a)$ be the probability that one draw at setting $\rho$ answers $a$, which is the $N \to \infty$ limit of $\bar p$; for \ose{}, $\bar p_\lambda(a) = p_\lambda\big(a(y) = a \mid q\big)$. Then $\bar A(\rho) = 2\big(1 - \bar p_\rho(a_\star)\big)$ and $D(\rho) = 1 - \sum_a \bar p_\rho(a)^2$, and \eqref{eq:ambiguity} reads $\|\bar p_\rho - e_\star\|^2 = \bar A(\rho) - D(\rho)$.

\begin{proposition}[profitable exploration]\label{prop:profit}
The aggregate error $\|\bar p_\rho - e_\star\|^2$ falls with $\rho$ if and only if $\dd D/\dd\rho > \dd\bar A/\dd\rho$.
\end{proposition}

\begin{proof}
Differentiate $\bar A(\rho) - D(\rho)$ with respect to $\rho$.
\end{proof}



\noindent
The ratio $\eta(\rho) = (\dd D/\dd\rho)/(\dd\bar A/\dd\rho)$ of \S\ref{sec:aggregate} is the exploration efficiency of a perturbation family, and Proposition~\ref{prop:profit} says that exploration pays exactly when $\eta > 1$. Two caveats are worth stating. First, $\bar A$ and $D$ are defined on the answer distribution, not on the token distribution, so a perturbation that changes the text without changing the parsed answer moves neither. \rev{Second, plurality voting is not the squared-error minimiser: \eqref{eq:ambiguity} describes the whole distribution $\bar p$, while the vote reads only its peak. More diversity can split the correct mass as well as the wrong mass, so Proposition~\ref{prop:profit} is a guide, not a criterion for the vote. The exact criterion is Proposition~\ref{prop:vote}, which we prove next and measure in Appendix~\ref{app:vote}.}

\rev{
\paragraph{Proof of Proposition~\ref{prop:vote}.}
Let $n(a)$ be the number of the $N$ draws that answer $a$. \emph{Case $m > 0$.} Then $p_\star > 0$, and the vote is wrong only if $n(a_\star) \le n(a)$ for some wrong answer $a$ with $p(a) > 0$, or if $n(a_\star) = 0$. For a fixed wrong $a$, the variables $X_n := \mathbbm{1}[a_n = a_\star] - \mathbbm{1}[a_n = a]$ are independent, lie in $[-1, 1]$ and have mean $p_\star - p(a) \ge m$. By Hoeffding's inequality,
\begin{equation}
  \Pr\big(n(a_\star) \le n(a)\big) = \Pr\Big(\textstyle\sum_{n=1}^N X_n \le 0\Big) \le \exp\!\Big(-\frac{2 (N m)^2}{4N}\Big) = e^{-N m^2/2}.
\end{equation}
Also $\Pr\big(n(a_\star) = 0\big) = (1 - p_\star)^N \le e^{-N p_\star} \le e^{-N m^2/2}$, since $p_\star \ge m \ge m^2/2$. A union bound over the $K - 1$ wrong answers with $p(a) > 0$ and the event $n(a_\star) = 0$ gives $K e^{-N m^2/2}$. \emph{Case $m < 0$.} Let $a_w$ be a wrong answer with $p(a_w) = w$. The vote is right only if $n(a_\star) > n(a_w)$. With $X_n := \mathbbm{1}[a_n = a_\star] - \mathbbm{1}[a_n = a_w]$, of mean $m < 0$, Hoeffding's inequality gives $\Pr\big(\sum_n X_n > 0\big) \le e^{-N m^2/2}$. \hfill$\square$
}

\subsection{Selection: why full likelihood fails, and the span fix}\label{app:selection-span}

Given $N$ candidates $y^{(1..N)} \sim p_\lambda$, the any-order log-likelihood splits into the answer span $a(y)$ and the rest $r(y)$, that is, the reasoning and the padding:
\begin{equation}
  \E_\sigma\big[\log p_\theta(y \mid q, \sigma)\big]
  = \E_\sigma\big[\log p_\theta(a \mid q, r, \sigma)\big]
  + \E_\sigma\big[\log p_\theta(r \mid q, \sigma)\big].
  \label{eq:split}
\end{equation}
The second term is two orders of magnitude larger than the first and carries no information about correctness. On short-answer tasks it is the padding tail, which every order assigns probability near one and which is largest for the emptiest drafts. On Countdown it is long, predictable reasoning that never reaches an answer. Full-response likelihood therefore picked an unparsable draft $49$--$75\%$ of the time, above the $53\%$ base rate, and normalising by length did not help. The model endorses its own errors, and a score that sums this endorsement over every token is the worst rule we tested (\S\ref{sec:selrules}).

The span score \eqref{eq:span} scores only the tokens that carry the outcome, given everything else, at a cost of one masked forward pass over the answer positions per candidate. It is still the model's own infilling objective, restricted to the span where the orders disagree about the outcome. It beats voting at $N \le 8$ and loses to it at $N = 16$. The likelihood-weighted vote in \eqref{eq:span} combines the two: it is the span rule when all answers differ, and it approaches plurality as $N$ grows. Since it gains at most $+2.3$ points at $N = 4$ and nothing by $N = 16$, plurality is \ose{}'s default and the weighted vote its small-$N$ variant.

\paragraph{Canonicalisation.}
Answers are canonicalised before they are tallied. The numeric value for mathematics, the option letter for multiple choice, and, for Countdown, the evaluated value together with the multiset of operands used, which encodes the use-each-number constraint without reference to the target. Dividing the span score by an unconditional prior over the span (PMI-style normalisation) lowered Countdown accuracy by $9$ points.

\subsection{Where to spend the perturbation: adaptive \texorpdfstring{$\lambda$}{lambda}}\label{app:adaptive}

A constant $\lambda$ spends the same perturbation at every step, which need not be optimal: some steps carry a real choice between positions, and others do not. Let $D_k(\lambda_k)$ be the diversity gained and $C_k(\lambda_k)$ the quality cost at step $k$. Maximising $\sum_k D_k$ under a budget $\sum_k C_k \le B$ gives the water-filling condition $\dd D_k/\dd\lambda_k = \mu\, \dd C_k/\dd\lambda_k$ at every step with $\lambda_k > 0$: spend the perturbation where diversity is cheap. A closed-form instantiation reads both quantities off the logits,
\begin{equation}
\lambda_k = \mathrm{clip}\!\left(c \cdot \frac{\mathrm{spread}_k}{\mathrm{gap}_k + 0.05},\; 0,\; 16\right),
\label{eq:adaptive}
\end{equation}
where $\mathrm{spread}_k$ measures how much the position scores differ at step $k$ and $\mathrm{gap}_k$ is the distance between the top two. So $\lambda_k$ is large when many positions are nearly equally good, and small when one position clearly leads. Setting $c = 0$ reproduces the default sampler exactly, which makes \eqref{eq:adaptive} a strict generalisation of the baseline. In our runs a per-task constant $\lambda$ matched or beat this rule (\S\ref{sec:constant}), so \ose{} keeps a single hyperparameter, and $\lambda = 1$, fixed before any result was seen, is what every headline number uses.

\subsection{Order-diverse GRPO}\label{app:grpo}

Written out, the gradient of Proposition~\ref{prop:grpo} is
\begin{equation}
\nabla_\theta J_\lambda = \E_{\sigma\sim\pi_\lambda}\E_{y\sim\pth(\cdot\mid q,\sigma)}\Big[R(y)\sum_i \nabla_\theta \log \pth\big(y_i \mid s_{b(i)}, q\big)\Big],
\label{eq:pg-app}
\end{equation}
with $b(i)$ the step at which position $i$ was committed.

\begin{proof}[Proof of Proposition~\ref{prop:grpo}]
Treat the order rule as part of the environment, so that $\sigma \sim \pi_\lambda$ does not depend on $\theta$. Then $J_\lambda(\theta) = \E_{\sigma \sim \pi_\lambda} \sum_y \pth(y \mid q, \sigma) R(y)$, and differentiating under the expectation over $\sigma$ gives $\nabla_\theta J_\lambda = \E_{\sigma} \sum_y R(y)\, \nabla_\theta \pth(y \mid q, \sigma)$. The likelihood-ratio identity $\nabla_\theta \pth = \pth \nabla_\theta \log \pth$ and the factorization $\log \pth(y \mid q, \sigma) = \sum_i \log \pth(y_i \mid s_{b(i)}, q)$, which holds because nothing is remasked and $y$ together with $\sigma$ fixes every canvas, give \eqref{eq:pg-app}. If $\pth$ is order-consistent then $\pth(\cdot \mid q, \sigma) = P(\cdot \mid q)$ for every $\sigma$ by Proposition~\ref{prop:free}, so the inner expectation does not depend on $\sigma$ and $J_\lambda = J_0$.
\end{proof}

\paragraph{Why no importance weights are needed.}
\ose{} rollouts look off-policy: the policy never chooses the order, and the order distribution $\pi_\lambda$ is not the one used at deployment. They are not off-policy in the sense that matters for the estimator. The order $\sigma$ is drawn by the environment, not by $\pth$, exactly as the confidence ranking is in every dLLM policy-gradient method, and at every step the token is drawn from $\pth$ itself. The rollouts are therefore on-policy for $J_\lambda$, the reward under \ose{} decoding, and the plain estimator \eqref{eq:pg-app} is unbiased for $\nabla_\theta J_\lambda$ with no ratio. What $\lambda$ changes is the objective, $J_\lambda$ in place of $J_0$. For an order-consistent model the two coincide; for a real model they can differ, which is why \S\ref{sec:rl} decodes the trained policy with the default sampler ($\lambda = 0$) and checks that the gain transfers. Temperature does not have this property: it changes the action distribution, so an unbiased estimator of $J_0$ needs a per-token ratio.

\paragraph{Why dead groups come back.}
A GRPO group contributes a gradient only if its $G$ rewards are not all equal. Under a nearly deterministic sampler the $G$ rollouts are nearly identical (\S\ref{sec:diagnosis}), so the group is almost always all-correct or all-wrong. The probability that a group is mixed rises with the rate at which two rollouts give different answers, and by Propositions 4.3--4.4 raising $\lambda$ raises that rate \rev{while the change in mean reward goes to zero with the disagreement between orders}: the diversity is created by the order mixture, and its cost is \rev{controlled} by the same quantity that creates it. \S\ref{sec:rl} measures how many dead groups come back and whether the policy improves.

\section{Experimental details}
\label{app:setup}

We emphasize two experimental details. First, the answer of each draw is read from the finished text, and the vote needs no extra forward pass. Draw $n$ uses the same token-noise seed in every evaluated method (common random numbers). So two methods differ only where their commit sets differ, and every confidence interval is a paired bootstrap over prompts.


\paragraph{Answer extraction and canonical keys.} GSM8K: last boxed expression or last number, compared as a numeric value. MATH500: last boxed expression, math equivalence. ARC-C, RACE, MMLU: the option letter. Countdown: a valid expression over the given numbers equal to the target; the vote key is the evaluated value together with the multiset of operands used, which encodes the use-each-number constraint without reference to the target (value-only key: 56.4 vs 59.2; raw string: 46.3, on random 16-draw subsets). 
Draws with no parsable answer get no vote; if every draw is unparsable the prompt is wrong.

\paragraph{Protocol.} Three seeds are three independent draw sets (seed bases 0, 1 and 2). Draw $n$ of prompt $p$ uses the same token-noise seed in every method (common random numbers). So methods differ only where their commit sets differ. Sweeps use the 200 prompts of each task with 8 draws per seed. CIs are 95\% bootstrap over prompts, paired across methods. 

\paragraph{\hex{} on Dream.} Dream has no block mode; we add \texttt{block\_length} so that the response is decoded in $L/b$ blocks left to right, $K/n_{\text{blocks}}$ steps each, with Dream's own schedule inside a block and only the current block committable; \texttt{block\_length} $=L$ is byte-identical to the unblocked sampler (test). The block size is cycled over draws, $\{8,16,32,64,128\}[d \bmod 5]$, so $N=8$ and $N=16$ cycle all five sizes, at $T=0.9$ (the paper's setting) and $T=0.1$. LLaDA decodes in blocks naively. The runner sets the block size per draw and never mixes block sizes in a batch.

\section{Answer diversity: the Gini--Simpson index}
\label{app:gini}

\paragraph{Definition.} Fix a prompt $q$ and $N$ draws with canonicalised answers $a^{(1)},\dots,a^{(N)}$ (Algorithm~\ref{alg:ose}; draws with no parsable answer all receive the same key $\varnothing$). Let $n_a$ be the number of draws whose answer is $a$ and $p_a = n_a/N$ its share. The answer diversity of the draw set is
\begin{equation}
D \;=\; 1 - \sum_a p_a^2 ,
\label{eq:gini}
\end{equation}
the Gini--Simpson index of the answer distribution which the probability that two draws picked at random (with replacement) give different answers. $D = 0$ when all $N$ draws agree and $D = 1 - 1/N$ when all differ (0.875 for $N=8$, 0.9375 for $N=16$). We report the mean of $D$ over prompts, each seed's draws forming their own set, with 95\% bootstrap CIs over prompts.

\paragraph{Worked example.} Eight draws with answers $\{42, 42, 42, 42, 42, 17, 17, 9\}$ give $p = (5/8, 2/8, 1/8)$, $\sum_a p_a^2 = (25 + 4 + 1)/64 = 30/64$ and $D = 1 - 30/64 = 0.531$; the majority vote returns 42 with share $5/8$. \cref{tab:gini} lists $D$ for the common splits of eight draws. It is the key to reading \cref{tab:m2}: GSM8K's $\lambda=0$ value 0.03 means that almost every prompt has eight identical answers; $\lambda=1$'s 0.18 is on average a 7--1 split; MATH500's 0.57 at $\lambda=1$ is about a 4--2--2 split.

\begin{table}[h]
\centering\small
\caption{Gini--Simpson index $D$ for splits of $N=8$ draws over answers (counts of the distinct answers).}
\label{tab:gini}
\begin{tabular}{lccccccccccc}
\toprule
split & 8 & 7--1 & 6--2 & 6--1--1 & 5--3 & 4--4 & 5--2--1 & 4--2--2 & 3--3--2 & 2--2--2--2 & eight distinct \\
\midrule
$D$ & 0 & 0.219 & 0.375 & 0.406 & 0.469 & 0.500 & 0.531 & 0.625 & 0.656 & 0.750 & 0.875 \\
\bottomrule
\end{tabular}
\end{table}

\paragraph{Why this index.} It is the empirical form of the diversity term in the ambiguity decomposition \eqref{eq:ambiguity}. Each draw commits to one answer, so its member vector is one-hot, $f_n = e_{a^{(n)}}$, and the mixture over the $N$ draws is $\bar f = (p_a)_a$. With $\|e_a - \bar f\|^2 = (1-p_a)^2 + \sum_{b\neq a} p_b^2 = 1 - 2p_a + \sum_b p_b^2$ and $\frac1N \sum_n p_{a^{(n)}} = \sum_a p_a^2$,
\begin{equation}
\frac1N \sum_{n=1}^{N} \big\|e_{a^{(n)}} - \bar f\big\|^2 \;=\; 1 - 2\sum_a p_a^2 + \sum_b p_b^2 \;=\; 1 - \sum_a p_a^2 \;=\; D .
\end{equation}
The same plug-in turns the average member error of \eqref{eq:ambiguity} into $\frac1N \sum_n \|e_{a^{(n)}} - e_{y^*}\|^2 = 2\,(1 - \Abar)$, with $\Abar$ the single-draw accuracy. So the two numbers in every cell of \cref{tab:m2} are the two terms of \eqref{eq:ambiguity} estimated from the same draws, which is what Proposition~\ref{prop:profit} and the efficiency $\eta$ is needed. Compared with the entropy of the answer distribution, $D$ is bounded, needs no logarithm of small counts, and has the direct meaning above.

\paragraph{What it does not measure.} $D$ is blind to correctness: eight different wrong answers give $D = 0.875$, eight copies of the right answer give $D = 0$. That is why $D$ always appears next to the single-draw accuracy (\cref{tab:m2}), and why the vote (\cref{tab:main}) and $\pass$ are reported on their own.

\section{Implementation notes}
\label{app:impl}

\paragraph{Gumbel-top-$k$.} Adding i.i.d.\ Gumbel(0,1) noise to $-\rank_i/\lambda$ and taking the top $n_k$ is equivalent to sampling $n_k$ positions without replacement from the Plackett--Luce distribution with weights $\exp(-\rank_i/\lambda)$. Scores are $-\rank_i + \lambda g_i$, so $\lambda$ can also vary per position (used by the spatial variant, Appendix~\ref{app:adaptive}). At $\lambda=0$ the noise vanishes and the commit set is the default sampler's; this is a regression test ($\lambda=0$, $c=0$ and block $=L$ all reproduce Dream token for token; 73 CPU tests).

\paragraph{Span scoring \eqref{eq:span}.} After generation, run the grader's extraction rule on the finished text to get the answer's character range; map it to token positions with the tokenizer's offset mapping; put masks back on those positions only, keep the prompt, the reasoning, the wrapper tokens (\texttt{\textbackslash boxed\{}, \texttt{<answer>}) and the padding tail visible; one forward pass; sum the log-probabilities of the original answer tokens (for a one-token letter this is exact; for a multi-token answer it is the product of marginals under a joint mask, which we use because spans are short). A draw with no parsable answer is ranked last. Nothing is scored during generation; every candidate is a complete canvas.

\section{Selection rules}
\label{app:selection}
\label{sec:selrules}

\question{Given the same $N$ \ose{} draws, is the majority vote the right way to pick the answer, or does the model's own likelihood do better?}

The natural score for $N$ candidates $y^{(1..N)} \sim p_\lambda$ is the model's own any-order log-likelihood, and it fails for an instructive reason. Split a candidate into its answer span $a(y)$ and the rest $r(y)$, the reasoning and the padding: the score splits the same way, and the term for the rest is two orders of magnitude larger while carrying no information about correctness. Full-response likelihood picked an unparsable draft $49$--$75\%$ of the time, above the $53\%$ base rate (Appendix~\ref{app:selection}). The fix is to score only the tokens that carry the outcome, given everything else:
\begin{equation}
  S_a(y) := \E_{\sigma \sim \pi_\lambda}\big[\log p_\theta\big(a(y) \mid q, r(y), \sigma\big)\big],
  \qquad
  \hat y = \argmax_a \sum_{n:\, a(y^{(n)}) = a} \exp\big(S_a(y^{(n)})\big).
  \label{eq:span}
\end{equation}
The span score on the left costs one masked forward pass per candidate and beats voting at $N \le 8$; the weighted vote on the right reduces to it when all answers differ and approaches plurality as $N$ grows. Since it gains at most $+2.3$ points at $N = 4$ and nothing by $N = 16$, plurality over canonicalised answers is \ose{}'s default and the weighted vote its small-$N$ variant; canonicalisation in Appendix~\ref{app:selection}). A per-step $\lambda$ did not beat a constant (Appendix~\ref{app:adaptive}), so $\lambda = 1$, fixed before any result was seen, is what every headline number uses.

\begin{table}[h]
\centering\small
\caption{Selection over the same 16 \ose{} draws, Dream, full test sets, three seeds.  Weighted votes and every $N$: \cref{tab:wvote}.}
\label{tab:selection}
\begin{tabular}{lcccc}
\toprule
task & vote@16 & answer-span likelihood \eqref{eq:span} & full-response likelihood & pass@16 \\
\midrule
MATH500 & \textbf{58.7} & 48.1 & 39.2 & 73.7 \\
GSM8K & \textbf{89.0} & 86.3 & 84.5 & 96.2 \\
ARC-C & \textbf{91.1} & 88.7 & 87.0 & 98.2 \\
RACE & \textbf{87.0} & 85.0 & 80.7 & 95.9 \\
Countdown & \textbf{60.7} & 49.2 & 22.3 & 78.9 \\
\bottomrule
\end{tabular}
\end{table}

\result{The vote wins on every task and both models (\cref{tab:selection}). Full-response likelihood is a bad selector everywhere, and on Countdown it is worse than a random draw, because it prefers unparsable drafts. The answer-span score removes that pathology but still trails the vote by 2--11 points at $N=16$; as a vote weight it helps only at small $N$ on Countdown and MATH500 (+5 at $N=4$--$8$) and nowhere by $N=16$. Picking the single most likely draw is always the worst option.}


\begin{table}[h]
\centering\small
\caption{Likelihood-weighted vote \eqref{eq:span}, $\Delta$ versus the majority vote on the same random $N$-subsets (32 per prompt), Dream, three seeds, and the single most likely draw.}
\label{tab:wvote}
\resizebox{\linewidth}{!}{%
\begin{tabular}{lcccc}
\toprule
task & $N$ & weights $=$ any-order ($K=2$) & weights $=$ answer span & argmax (single most likely draw) \\
\midrule
Countdown & 4 / 8 / 16 & +0.8 / +0.9 / $-1.8$ & \textbf{+4.7}  / \textbf{+5.3} / $-0.8$ & $-15.6$ / $-26.9$ / $-44.5$ \\
MATH500 & 4 / 8 / 16 & +1.0 / +0.4 / +0.0 & \textbf{+2.3}  / +1.0 / $-0.2$ & $-10.9$ / $-18.2$ / $-23.3$ \\
GSM8K & 4 / 8 / 16 & +0.3 / +0.2 / $-0.2$ & $-0.1$ / $-0.0$ / $-0.3$ & $-2.6$ / $-3.9$ / $-5.1$ \\
RACE & 4 / 8 / 16 & +0.1 / +0.0 / +0.1 & +0.4 / +0.1 / +0.0 & $-5.4$ / $-6.9$ / $-7.9$ \\
\bottomrule
\end{tabular}}
\end{table}

\paragraph{Why full-response likelihood fails (Countdown, 256 prompts $\times$ 3 seeds).} Full-response rules pick a draft with no parsable answer 49\% (sequential log-probability), 64\% (any-order $K=4$) and 75\% (pseudo-likelihood) of the time, against a 53\% base rate; content-only normalisation changes nothing (22.3 vs 22.3). The drafts they prefer are long, truncated, highly predictable reasoning (mean 245 content tokens). Random-subset controls at $N=16$: majority vote with the canonical key 59.2 [54.4, 64.0]; answer-span likelihood 49.2 [44.3, 53.9] (43.5 at $N=8$, 34.5 at $N=4$, never unparsable); span + PMI-style normaliser 40.4; random among parsable draws 29.5; random among all draws 15.1; full-response likelihood 22.3; pass@16 78.9. 
The majority vote is the best rule in every cell at $N=16$, and the answer-span rule ties it only at $N\le 8$ on Countdown and RACE.

\section{A constant $\lambda$ suffices: adaptive and spatial $\lambda$}
\label{sec:constant}

\paragraph{Closed-form schedule.} In \eqref{eq:adaptive}, $\mathrm{spread}_k$ is the standard deviation of the untempered entropies of the top-8 candidate positions and $\mathrm{gap}_k$ is how much more certain the top-ranked position is than the alternatives; $c=0$ reproduces the $\lambda=0$ sampler.

\noindent\begin{minipage}[t]{0.52\linewidth}
\vspace{0pt}
\question{Does the closed-form adaptive schedule of \S\ref{app:adaptive} beat a constant $\lambda$?}
\smallskip

\result{No, \cref{fig:adaptive} shows that. The schedule matches the best constant on GSM8K, ARC-C and RACE and loses on MATH500, Countdown and MMLU; other values of $c$ do worse (Appendix~\ref{app:adaptive}). The best constant differs by task, $\lambda\approx 1$ where generation is long and $2$--$4$ on short answers, and $\lambda=1$ is within noise of it everywhere.}
\smallskip

\end{minipage}\hfill
\begin{minipage}[t]{0.45\linewidth}
\vspace{0pt}
\centering
\includegraphics[width=\linewidth]{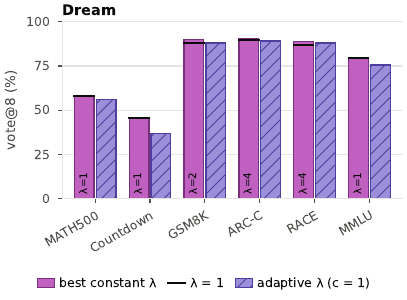}
\captionof{figure}{vote@8 on Dream, 200 prompts, three seeds: the best constant $\lambda$ (value in the bar; black line $=\lambda=1$) against the adaptive schedule, $c=1$. All $\lambda$ and $c$: \cref{tab:adaptive}.}
\label{fig:adaptive}
\end{minipage}

\begin{table}[h]
\centering\small
\caption{Vote@8, 200 prompts, three seeds.}
\label{tab:adaptive}
\begin{tabular}{lcccccccc}
\toprule
task & $\lambda=0$ & $\lambda=0.5$ & $\lambda=1$ & $\lambda=2$ & $\lambda=4$ & adaptive $c=0.5$ & $c=1$ & $c=2$ \\
\midrule
GSM8K & 80.5 & 86.2 & 87.8 & \textbf{90.2} & 87.0 & 85.0 & 88.0 & 87.0 \\
MATH500 & 42.5 & 55.5 & \textbf{58.2} & 54.8 & 48.2 & 54.2 & 56.2 & 50.0 \\
Countdown & 13.0 & 41.0 & \textbf{45.8} & 39.2 & 33.2 & 38.0 & 36.8 & 30.8 \\
ARC-C & 83.0 & 89.5 & 89.5 & 90.2 & \textbf{90.5} & 86.2 & 89.2 & 89.2 \\
RACE & 82.0 & 86.5 & 86.8 & 88.0 & \textbf{88.8} & 85.8 & 88.0 & 87.5 \\
MMLU & 74.5 & 75.0 & \textbf{79.5} & 74.8 & 75.0 & 75.2 & 75.5 & 73.8 \\
\bottomrule
\end{tabular}
\end{table}

\paragraph{Spatial $\lambda$.} Rank-softening is $-\rank + \lambda\cdot\mathrm{Gumbel}$, so $\lambda$ can vary per position. Keeping $\lambda=0$ on positions whose proposed token is format skeleton (\texttt{<}, \texttt{>}, \texttt{\{}, \texttt{\}}, \texttt{\textbackslash boxed}, specials, the tag payloads) and, in a second variant, on digits and operators, did not raise Countdown's parse rate: $\lambda=0$ 42.6\%, uniform $\lambda=1$ 46.9\%, variants 41.7\% and 45.4\%; vote@8 45.3 and 46.5 vs 44.9 (+0.4 [$-3.5$, +4.3], +1.6 [$-3.9$, +7.2]). The unparsable half is a length-limit effect present in the $\lambda=0$ sampler (55\% of its outputs hit 256 tokens).

\section{Main-result details}
\label{app:main}

\begin{table}[h]
\centering\small
\caption{vote@$N$ on full test sets, three seeds, paired 95\% CIs. \ose{}($\lambda=1$) against the default sampler ($\lambda=0$; $T=0.1$ on Dream, $T=0$ on LLaDA), whose vote is self-consistency. $\pass$ and single-draw accuracy over the same draws. Dream $N=16$, LLaDA $N=8$.}
\label{tab:main}
\resizebox{\linewidth}{!}{%
\begin{tabular}{llccccc}
\toprule
model $\cdot$ task & $N$ & \ose{}($\lambda=1$) & default ($\lambda=0$) & $\Delta$ [95\% CI] & $\pass$ \ose{} / default & single-draw \ose{} / default \\
\midrule
Dream $\cdot$ MATH500 & 16 & \textbf{58.7} & 39.4 & \textbf{+19.3 [+15.4, +23.2]} & 73.7 / 46.0 & 35.1 / 32.8 \\
Dream $\cdot$ GSM8K & 16 & \textbf{89.0} & 82.7 & \textbf{+6.3 [+4.9, +7.8]} & 96.2 / 85.6 & 81.7 / 82.6 \\
Dream $\cdot$ MMLU & 16 & \textbf{74.6} & 68.8 & \textbf{+5.8 [+4.0, +7.7]} & 92.5 / 76.1 & 65.5 / 65.1 \\
Dream $\cdot$ RACE & 16 & \textbf{87.0} & 82.4 & \textbf{+4.6 [+2.2, +7.1]} & 95.9 / 88.1 & 80.2 / 79.8 \\
Dream $\cdot$ ARC-C & 16 & \textbf{91.1} & 88.1 & \textbf{+3.0 [+1.7, +4.4]} & 98.2 / 91.3 & 85.9 / 85.9 \\
Dream $\cdot$ Countdown & 16 & \textbf{60.7} & 15.2 & \textbf{+45.5 [+39.3, +51.8]} & 78.9 / 15.2 & 15.3 / 15.2 \\
\midrule
LLaDA $\cdot$ MATH500 & 8 & \textbf{45.6} & 36.0 & \textbf{+9.6 [+6.4, +12.6]} & 64.2 / 46.3 & 36.2 / 35.1 \\
LLaDA $\cdot$ GSM8K & 8 & \textbf{82.9} & 77.1 & \textbf{+5.8 [+4.2, +7.4]} & 92.1 / 82.3 & 76.8 / 77.0 \\
LLaDA $\cdot$ MMLU & 8 & \textbf{65.7} & 60.3 & \textbf{+5.5 [+3.6, +7.3]} & 83.8 / 70.6 & 59.5 / 57.8 \\
LLaDA $\cdot$ RACE & 8 & \textbf{86.4} & 83.6 & \textbf{+2.8 [+0.6, +5.0]} & 93.6 / 87.8 & 78.4 / 79.4 \\
LLaDA $\cdot$ ARC-C & 8 & \textbf{86.4} & 81.1 & \textbf{+5.3 [+3.7, +7.0]} & 95.6 / 85.4 & 79.6 / 77.3 \\
LLaDA $\cdot$ Countdown & 8 & \textbf{42.6} & 18.2 & \textbf{+24.4 [+18.8, +30.3]} & 69.1 / 19.7 & 19.5 / 18.0 \\
\bottomrule
\end{tabular}}
\end{table}

\begin{table}[h]
\centering\scriptsize
\caption{ \ose{} vote / default-sampler ($\lambda=0$) vote / \ose{} $\pass$.}
\label{tab:perN}
\resizebox{\linewidth}{!}{%
\begin{tabular}{lccccc}
\toprule
Dream & $N=1$ & $N=2$ & $N=4$ & $N=8$ & $N=16$ \\
\midrule
GSM8K & 82.2 / 82.8 / 82.2 & 82.2 / 82.8 / 89.0 & 86.1 / 82.7 / 92.7 & 87.6 / 82.7 / 94.8 & 89.0 / 82.7 / 96.2 \\
MATH500 & 34.4 / 34.2 / 34.4 & 39.3 / 35.8 / 48.1 & 48.0 / 38.0 / 57.3 & 53.8 / 39.8 / 67.3 & 58.7 / 39.4 / 73.7 \\
ARC-C & 86.4 / 86.3 / 86.4 & 88.2 / 87.2 / 92.8 & 90.0 / 87.5 / 95.7 & 90.9 / 87.9 / 97.3 & 91.1 / 88.1 / 98.2 \\
RACE & 78.7 / 80.0 / 78.7 & 81.7 / 80.4 / 88.1 & 85.0 / 82.4 / 91.7 & 86.4 / 82.2 / 94.2 & 87.0 / 82.4 / 95.9 \\
MMLU & 65.0 / 64.9 / 65.0 & 68.7 / 66.2 / 76.8 & 72.4 / 68.5 / 84.0 & 74.5 / 69.3 / 88.9 & 74.6 / 68.8 / 92.5 \\
Countdown & 15.0 / 15.2 / 15.0 & 21.9 / 15.2 / 26.4 & 33.2 / 15.2 / 45.3 & 44.9 / 15.2 / 65.8 & 60.7 / 15.2 / 78.9 \\
\midrule
LLaDA & $N=1$ & $N=2$ & $N=4$ & $N=8$ & \\
\midrule
GSM8K & 75.7 / 76.8 / 75.7 & 75.8 / 76.9 / 84.3 & 81.5 / 76.9 / 88.6 & 82.9 / 77.1 / 92.1 & \\
MATH500 & 35.8 / 36.2 / 35.8 & 36.9 / 36.4 / 45.8 & 41.6 / 36.8 / 56.6 & 45.6 / 36.0 / 64.2 & \\
ARC-C & 80.0 / 77.0 / 80.0 & 83.4 / 78.8 / 88.6 & 85.5 / 80.2 / 93.1 & 86.4 / 81.1 / 95.6 & \\
RACE & 78.4 / 79.4 / 78.4 & 82.8 / 80.9 / 86.6 & 84.8 / 82.1 / 91.3 & 86.4 / 83.6 / 93.6 & \\
MMLU & 60.6 / 57.5 / 60.6 & 62.5 / 59.1 / 69.6 & 64.3 / 60.3 / 77.3 & 65.7 / 60.3 / 83.8 & \\
Countdown & 20.1 / 18.8 / 20.1 & 21.5 / 18.8 / 32.2 & 28.9 / 19.3 / 51.6 & 42.6 / 18.2 / 69.1 & \\
\bottomrule
\end{tabular}}
\end{table}


\paragraph{Countdown.} Only 47\% of \ose{} draws contain a parsable expression (the $\lambda=0$ sampler parses 42.6\%; 55\% of its outputs hit the 256-token limit). A random pick among parsable draws scores 29.5 against 15.1 among all draws, so about a third of the +45.5 is ``pick a draw that answered''. With $L=512$ the model reasons longer and parses less (21.9\% at $\lambda=0$, 27.1\% at $\lambda=1$; 75.8\% / 66.8\% length-limited), and the \ose{} gain survives (+37.1 [+30.9, +43.4] at $N=8$). Counting unparsable draws as votes gives 6.1 at $N=16$ (2.3 at $L=512$).

\paragraph{Screening experiment (GSM8K, 1,319 prompts $\times$ 8 draws).} Best-of-8: reseeded $\lambda=0$ draws 85.4; $\lambda=1$ 94.5 ($G_8 = +9.0$ [+7.4, +10.6]); $\lambda=4$ 95.3; $\lambda=16$ 89.3; $\lambda=64$ 81.8; uniform random order 74.5; untempered top-probability / margin 26.4 / 27.1. Perturbing the order near the $\lambda=0$ ranking is what works.


\section{Exploration efficiency, $\lambda$ sweep, and order $\times$ temperature}
\label{app:sweep}

\begin{figure}[h]
\centering
\includegraphics[width=\linewidth]{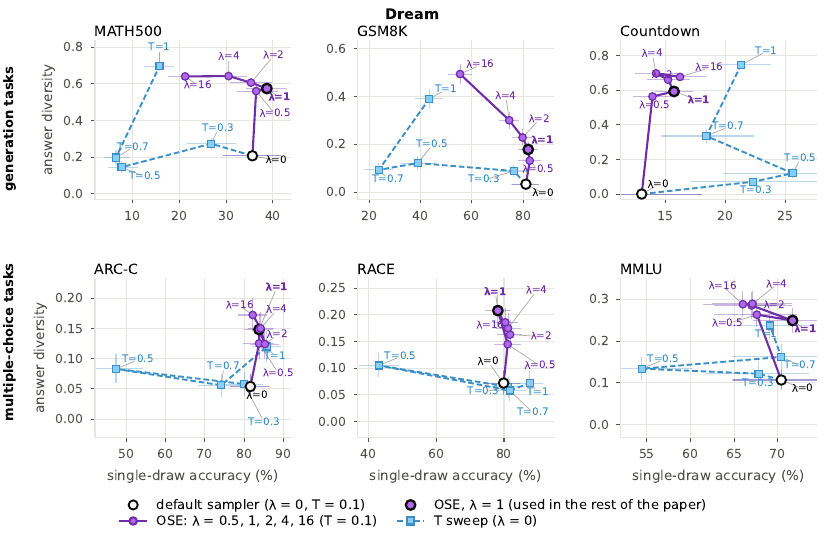}
\caption{Dream: answer diversity against single-draw accuracy, 200 prompts, 8 draws, three seeds, 95\% CIs. Both sweeps start at $\lambda=0$, $T=0.1$ (open circle): \ose{}($\lambda$) at $T=0.1$ (violet) and the $T$ sweep at $\lambda=0$ (light blue). \rev{A knob with no accuracy cost climbs straight up}. Top row: generation tasks; bottom: multiple choice.}
\label{fig:efficiency}
\end{figure}

\begin{figure}[h]
\centering
\includegraphics[width=\linewidth]{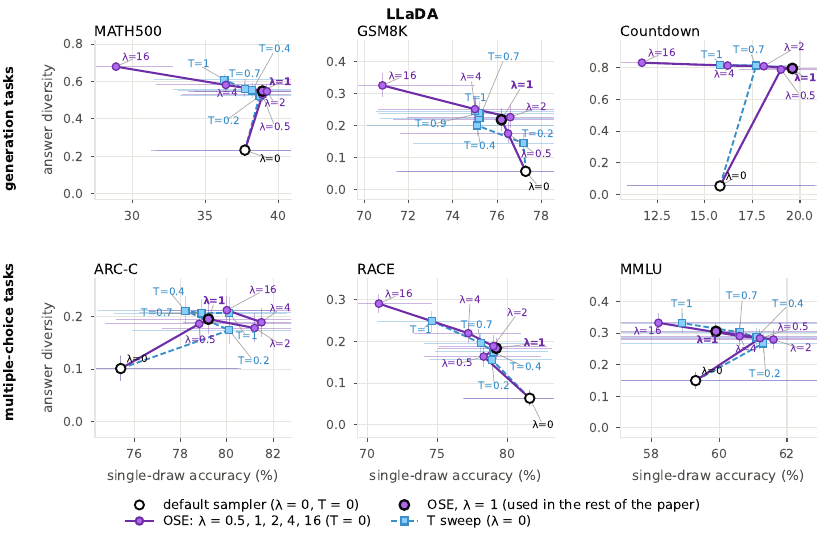}
\caption{LLaDA: answer diversity against single-draw accuracy. The open circle is $\lambda=0$, $T=0$, and the $T$ sweep is $\{0.2, 0.4, 0.7, 1.0\}$. Here both knobs climb at little cost and lie on one curve. The x-axes are narrow, so the horizontal CIs look wide.}
\label{fig:efficiency_llada}
\end{figure}

\paragraph{Every task.} Figure~\ref{fig:efficiency} plots the whole grid for Dream, Figure~\ref{fig:efficiency_llada} for LLaDA, and \cref{tab:m2} lists it with the temperature sweep. On every Dream task the \ose{} path climbs first and bends only at $\lambda=2$--$4$ (never on multiple choice up to $\lambda=16$), while the $T$ path slides left before it climbs; Countdown's higher single-draw accuracy at $T=0.3$--$0.5$ comes with almost no diversity, so its vote gains nothing. On LLaDA, \ose{}($\lambda=1$) buys more diversity than on Dream at no single-draw cost, and the $T$ path lies on the same curve, because its block sampler tolerates temperature.

\begin{table}[h]
\centering\scriptsize
\caption{Single-draw accuracy / answer diversity, 200 prompts, 8 draws, three seeds. \ose{}($\lambda$) at the default $T$; the temperature sweep at $\lambda=0$. For LLaDA the last column is $T=1.0$ ($T=0.9$ on GSM8K: 75.2 / 0.238).}
\label{tab:m2}
\resizebox{\linewidth}{!}{%
\begin{tabular}{lcccccccccc}
\toprule
Dream & $\lambda=0$ & $\lambda=0.5$ & $\lambda=1$ & $\lambda=2$ & $\lambda=4$ & $\lambda=16$ & $T=0.3$ & $T=0.5$ & $T=0.7$ & $T=1.0$ \\
\midrule
GSM8K & 81.1 / 0.033 & 82.6 / 0.131 & 82.0 / 0.178 & 79.8 / 0.228 & 74.6 / 0.300 & 55.4 / 0.493 & 76.4 / 0.088 & 38.9 / 0.121 & 23.7 / 0.093 & 43.4 / 0.390 \\
MATH500 & 35.6 / 0.207 & 36.4 / 0.560 & 38.7 / 0.574 & 35.3 / 0.606 & 30.5 / 0.642 & 21.2 / 0.640 & 26.8 / 0.273 & 7.6 / 0.145 & 6.4 / 0.197 & 15.7 / 0.696 \\
ARC-C & 81.6 / 0.054 & 83.8 / 0.125 & 83.8 / 0.148 & 85.3 / 0.124 & 84.2 / 0.150 & 82.2 / 0.172 & 80.0 / 0.058 & 47.4 / 0.083 & 74.2 / 0.056 & 85.8 / 0.120 \\
RACE & 79.9 / 0.072 & 81.1 / 0.145 & 78.2 / 0.208 & 81.8 / 0.163 & 81.2 / 0.175 & 80.4 / 0.186 & 81.2 / 0.065 & 43.1 / 0.105 & 81.7 / 0.058 & 87.6 / 0.072 \\
MMLU & 70.4 / 0.107 & 67.6 / 0.263 & 71.7 / 0.249 & 67.0 / 0.285 & 67.1 / 0.289 & 66.0 / 0.288 & 67.8 / 0.122 & 54.4 / 0.134 & 70.4 / 0.162 & 69.1 / 0.237 \\
Countdown & 13.0 / 0.000 & 13.9 / 0.563 & 15.7 / 0.592 & 15.2 / 0.660 & 14.2 / 0.696 & 16.2 / 0.676 & 22.3 / 0.071 & 25.6 / 0.120 & 18.4 / 0.335 & 21.3 / 0.746 \\
\midrule
LLaDA ($T=0$) & $\lambda=0$ & $\lambda=0.5$ & $\lambda=1$ & $\lambda=2$ & $\lambda=4$ & $\lambda=16$ & $T=0.2$ & $T=0.4$ & $T=0.7$ & $T=1.0$ \\
\midrule
GSM8K & 77.3 / 0.057 & 76.5 / 0.175 & 76.2 / 0.218 & 76.6 / 0.226 & 75.0 / 0.251 & 70.8 / 0.325 & 77.2 / 0.145 & 75.1 / 0.200 & 75.2 / 0.223 & 75.0 / 0.245 \\
MATH500 & 37.7 / 0.233 & 38.9 / 0.529 & 38.9 / 0.549 & 39.2 / 0.548 & 36.4 / 0.582 & 28.9 / 0.680 & 38.7 / 0.523 & 38.2 / 0.553 & 37.7 / 0.560 & 36.3 / 0.610 \\
ARC-C & 75.4 / 0.101 & 78.8 / 0.186 & 79.2 / 0.195 & 81.2 / 0.178 & 81.5 / 0.189 & 80.0 / 0.212 & 80.1 / 0.174 & 78.2 / 0.211 & 78.9 / 0.206 & 80.1 / 0.207 \\
RACE & 81.6 / 0.064 & 78.3 / 0.164 & 79.2 / 0.184 & 79.0 / 0.189 & 77.2 / 0.220 & 70.8 / 0.291 & 78.9 / 0.156 & 79.0 / 0.175 & 78.1 / 0.196 & 74.6 / 0.249 \\
MMLU & 59.3 / 0.150 & 61.2 / 0.284 & 59.9 / 0.306 & 61.6 / 0.280 & 60.6 / 0.291 & 58.2 / 0.333 & 61.3 / 0.268 & 61.1 / 0.287 & 60.6 / 0.303 & 58.9 / 0.332 \\
Countdown & 15.8 / 0.054 & 19.0 / 0.788 & 19.6 / 0.795 & 18.1 / 0.809 & 16.2 / 0.813 & 11.7 / 0.831 & 16.4 / 0.799 & 16.2 / 0.812 & 17.7 / 0.813 & 15.8 / 0.817 \\
\bottomrule
\end{tabular}}
\end{table}

The one single-draw difference at $\lambda=1$ that is not within $\pm 2$ points of $\lambda=0$ is LLaDA RACE (79.2 vs 81.6, $-2.4$; the CIs [75.0, 83.2] and [76.8, 86.4] overlap). On LLaDA, temperature is a usable knob: $T=0.9$ with block decoding costs 2.1 points on GSM8K for diversity 0.238, about $\lambda=1$'s 0.218. Figure~\ref{fig:efficiency_llada} plots the LLaDA grid in the layout of Figure~\ref{fig:efficiency}: the two families trace the same curve, and single-draw accuracy moves by less than its CI on every task up to $\lambda = 4$ and $T = 1.0$.

\begin{table}[h]
\centering\scriptsize
\caption{$\lambda$ sweep vs \hex{}: vote@8 (pass@8), 200 prompts, three seeds unless marked. The $\lambda=0$ column is the default sampler. The LLaDA MMLU row uses the 170 prompts that all arms share.}
\label{tab:sweep}
\resizebox{\linewidth}{!}{%
\begin{tabular}{lcccccccc}
\toprule
setting & $\lambda=0$ & $\lambda=0.5$ & $\lambda=1$ & $\lambda=2$ & $\lambda=4$ & $\lambda=16$ & \hex{} $T=0.9$ & \hex{} $T=0.1$ \\
\midrule
Dream $\cdot$ GSM8K & 80.5 (85.0) & 86.2 (92.0) & 87.8 (95.5) & \textbf{90.2} (96.5) & 87.0 (94.5) & 73.2 (88.5) & 91.0 (96.0) & 83.2 (87.2) \\
Dream $\cdot$ MATH500 & 42.5 (48.5) & 55.5 (66.5) & \textbf{58.2} (70.0) & 54.8 (68.5) & 48.2 (65.2) & 34.8 (52.2) & 41.8 (51.0) & 50.2 (60.5) \\
Dream $\cdot$ Countdown & 13.0 (13.0) & 41.0 (59.5) & \textbf{45.8} (67.0) & 39.2 (65.5) & 33.2 (61.0) & 36.0 (59.2) & 39.2 (67.5) & 25.5 (35.2) \\
Dream $\cdot$ ARC-C & 83.0 (87.0) & 89.5 (94.0) & 89.5 (96.2) & 90.2 (95.0) & \textbf{90.5} (97.5) & 87.2 (97.2) & 89.5 (98.0) & 88.0 (93.5) \\
Dream $\cdot$ MMLU & 74.5 (80.8) & 75.0 (90.5) & \textbf{79.5} (90.8) & 74.8 (92.2) & 75.0 (92.0) & 74.8 (91.2) & 79.0 (93.8) & 76.2 (86.5) \\
Dream $\cdot$ RACE & 82.0 (87.5) & 86.5 (93.8) & 86.8 (95.0) & 88.0 (95.0) & \textbf{88.8} (95.5) & 86.5 (95.5) & 86.5 (97.2) & 80.8 (89.0) \\
\midrule
LLaDA $\cdot$ GSM8K & 78.0 (82.5) & 80.8 (88.8) & 81.0 (92.8) & 83.0 (93.2) & \textbf{83.2} (92.8) & 83.0 (93.2) & 84.0 (93.5) & 82.2 (89.0) \\
LLaDA $\cdot$ MATH500 & 38.2 (47.8) & 47.2 (62.5) & 49.0 (64.2) & \textbf{51.5} (65.0) & 47.2 (65.2) & 43.2 (62.3) & 44.2 (63.0) & 44.2 (58.8) \\
LLaDA $\cdot$ Countdown & 15.5 (16.8) & 39.2 (68.0) & 42.0 (69.0) & \textbf{42.2} (69.8) & 35.2 (64.2) & 29.0 (57.0) & 31.0 (58.0) & 36.5 (63.0) \\
LLaDA $\cdot$ ARC-C & 79.0 (84.8) & 85.0 (94.5) & 86.0 (95.5) & 87.0 (98.0) & \textbf{89.0} (97.2) & 88.2 (96.8) & 87.2 (97.5) & 86.0 (94.0)\\
LLaDA $\cdot$ MMLU & 52.4 (65.3) & 57.5 (80.8) & \textbf{59.1} (81.8) & 58.1 (81.2) & 59.1 (79.9) & 58.3 (77.3) & 58.5 (79.7) & 58.8 (76.2) \\
LLaDA $\cdot$ RACE & 85.5 (88.0) & 84.5 (93.0) & 87.5 (93.2) & \textbf{87.8} (94.2) & 87.2 (94.8) & 86.0 (94.2) & 87.0 (95.0) & 86.8 (93.8) \\
\bottomrule
\end{tabular}}
\end{table}

\hex's single draw at $T=0.9$ is below \ose's on every setting (e.g.\ Dream MATH500 16.8 vs 38.7, LLaDA Countdown 12.6 vs 18.1), which is why it loses where the vote cannot repair the pool.

\begin{figure}[h]
\centering
\includegraphics[width=\linewidth]{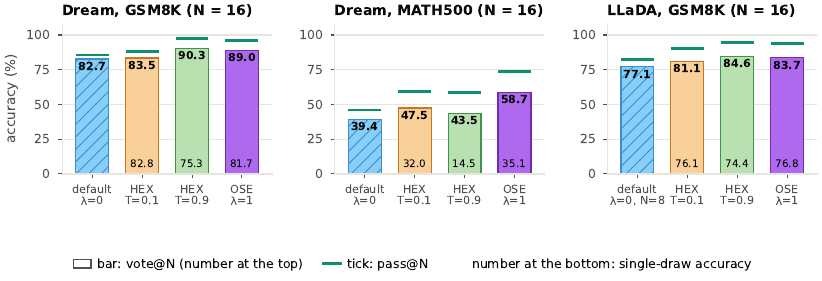}
\caption{Full test sets at $N=16$, three seeds: \ose{}($\lambda=1$) against \hex{} at both temperatures and the default sampler (LLaDA default sampler at $N=8$). Bars: vote@$N$; ticks: $\pass$; bottom numbers: single-draw accuracy. No $\lambda$ sweep was run at $N=16$; on the 200-prompt sweep $\lambda=2$ adds +2.5 [+0.5, +4.8] on Dream GSM8K.}
\label{tab:fullhex}
\end{figure}



\begin{table}[h]
\centering\small
\caption{The $2\times2$ grid $\lambda\in\{0,1\}\times T\in\{\text{default},\text{raised}\}$ on 14 settings ($N=8$, 200 prompts; raised $T=0.5$ on Dream, $0.4$ on LLaDA). It shows what \ose{}($\lambda=1$) adds to vote@8 at each $T$, and the interaction (raised $-$ default). Negative interaction means the two knobs are substitutes. Full grids are in \cref{tab:m6}.}
\label{tab:temperature}
\begin{tabular}{lccc}
\toprule
setting & \ose{} adds at default $T$ & \ose{} adds at raised $T$ & interaction \\
\midrule
Dream $\cdot$ Countdown & +32.8 & +7.4 & $-25.4$ \\
Dream $\cdot$ MATH500 & +15.7 & +5.5 & $-10.2$ \\
Dream $\cdot$ GSM8K & +7.3 & +3.4 & $-3.9$ \\
Dream $\cdot$ ARC-C / RACE / MMLU & +6.5 / +4.8 / +5.0 & +27.0 / +27.0 / +11.0 & +20.5 / +22.2 / +6.0 \\
LLaDA $\cdot$ Countdown ($N=4$) & +13.5 & +1.4 & $-12.1$ \\
LLaDA $\cdot$ MATH500 & +10.8 & +0.8 & $-10.0$ \\
LLaDA $\cdot$ ARC-C / MMLU & +7.0 / +4.8 & +1.5 / $-0.2$ & $-5.5$ / $-5.0$ \\
LLaDA $\cdot$ GSM8K / RACE & +3.0 / +2.0 & +2.2 / +0.3 & $-0.8$ / $-1.7$ \\
\bottomrule
\end{tabular}
\end{table}

The interaction is negative on every generation task of both models and on every LLaDA task (\cref{tab:temperature}), once the temperature is up, \ose{} adds a fraction of what it adds at the default $T$ (Countdown +7.4 vs +32.8). Dream's three multiple-choice tasks are the exception, for a clear reason that $T=0.5$ wrecks the single draw there and \ose{} repairs most of the vote, but the repaired level never beats \ose{} at $T=0.1$. On LLaDA the cell ``$\lambda=0$, $T=0.4$'' equals the cell ``$\lambda=1$, $T=0$'' on every task: two ways to buy the same diversity.

\begin{table}[h]
\centering\small
\caption{Order $\times$ temperature, cells.
It shows how increasing $\lambda$ on top of $T$ affects Dream ($N=8$, 200 prompts, three seeds, with $T=0.5$): vote@8.}
\label{tab:m6}
\resizebox{\linewidth}{!}{%
\begin{tabular}{lcccc}
\toprule
task & $\lambda=0$, $T=0.1$ & $\lambda=1$, $T=0.1$ & $\lambda=0$, $T=0.5$ & $\lambda=1$, $T=0.5$ \\
\midrule
Countdown & 13.0  & \textbf{45.8}  & 26.8  & 34.2  \\
MATH500 & 42.5  & \textbf{58.2}  & 10.0  & 15.5  \\
GSM8K & 80.5  & \textbf{87.8} & 38.8  & 42.2 \\
ARC-C & 83.0  & \textbf{89.5}  & 56.0  & 83.0  \\
RACE & 82.0  & \textbf{86.8}  & 55.0 & 82.0  \\
MMLU & 74.5  & \textbf{79.5}  & 62.5  & 73.5  \\
\bottomrule
\end{tabular}}
\end{table}


\paragraph{Composition Method (\ose{} $\lambda=1$ inside \hex's block cycling at $T=0.9$)~\cref{tab:sweep}.} No gain over either parent: Dream GSM8K +0.0 [$-4.7$, +4.7] vs \ose{} at $N=4$ (128 prompts, seed 0); LLaDA GSM8K +1.0 [$-0.2$, +2.2] vs \ose{} and +0.9 [$-0.2$, +2.2] vs \hex{} at $N=4$ (1,319 prompts). It shows again the two sources of diversity are substitutes.

\section{Generality: LLaDA and \hex}
\label{app:llada_gen}

Does the picture change on a second model whose sampler is not left-to-right and not deterministic? This section collects what is different on LLaDA; its main-table results are in \cref{tab:main} and Figure~\ref{fig:hex}.

The gains transfer (\cref{tab:main}, Figure~\ref{fig:scaling}), and three things differ, as the theory predicts. (i) \ose{}($\lambda=1$) buys \emph{more} diversity on LLaDA than on Dream at no single-draw cost (\cref{tab:m2}), because its realised order is less left-to-right and its factorization inconsistency $\iota$ is larger (Proposition~\ref{prop:mi}). (ii) Its block sampler tolerates temperature, so order and temperature lie on the same efficiency curve (Figure~\ref{fig:efficiency_llada}) and are interchangeable (\cref{tab:temperature}: every LLaDA interaction is negative). (iii) Consequently a tuned temperature is competitive on the short tasks: \hex{} at $T=0.9$ ties \ose{} on GSM8K and the default order ($\lambda=0$) at $T=0.9$ is 1.2 points ahead at $N=16$ (Figure~\ref{tab:fullhex}); \ose's clear wins on LLaDA are MATH500 and Countdown (Figure~\ref{fig:hex}).

In general, on LLaDA \rev{order is \emph{a} cheap axis}, not the only good one; it beats the default sampler everywhere and a tuned temperature where generation is long.


\begin{revblock}
\subsection{LLaDA at high temperature}
\label{app:llada_t09}

LLaDA's default sampler decodes in blocks, which keeps the end-of-text tail out of reach, so it tolerates a raised temperature (\cref{tab:m2}). We therefore compare \ose{} with LLaDA's own block sampler at $T = 0.9$, the temperature that \hex{} uses, on the full test sets. All three samplers are compared at the same $N = 4$ draws, against the default sampler ($T = 0$, $\lambda = 0$) on the same prompts (\cref{tab:llada_t09}).

\begin{table}[h]
\centering\scriptsize
\caption{LLaDA, change against the default sampler at $N = 4$ draws (points), mean over runs: raised temperature $T = 0.9$ against \ose{}($\lambda = 1$, $T = 0$). Full test sets.}
\label{tab:llada_t09}
\begin{tabular}{lcccccc}
\toprule
& \textsc{GSM8K} & \textsc{MATH500} & ARC-C & MMLU & RACE & \textsc{Countdown} \\
\midrule
$\Delta$ vote@4, $T = 0.9$ & $+4.2$ & $+1.7$ & $+5.3$ & $+3.4$ & $\mathbf{+3.9}$ & $+2.2$ \\
$\Delta$ vote@4, \ose{} & $\mathbf{+4.5}$ & $\mathbf{+4.8}$ & $+5.3$ & $\mathbf{+4.0}$ & $+2.7$ & $\mathbf{+9.6}$ \\
\midrule
$\Delta$ single draw, $T = 0.9$ & $-2.0$ & $-4.2$ & $+0.1$ & $-0.1$ & $-3.5$ & $-2.8$ \\
$\Delta$ single draw, \ose{} & $\mathbf{+0.1}$ & $\mathbf{+0.8}$ & $\mathbf{+2.5}$ & $\mathbf{+1.6}$ & $\mathbf{-0.3}$ & $\mathbf{+1.3}$ \\
\bottomrule
\end{tabular}
\end{table}

\paragraph{Results.} On the four short-answer tasks, $T = 0.9$ and \ose{} give a similar vote gain ($+3.4$ to $+5.3$ points), as on Dream with a tuned block decoder (Appendix~\ref{app:blockgrid}). On the two long-generation tasks \ose{} gains clearly more: $+4.8$ against $+1.7$ on \textsc{MATH500}, and $+9.6$ against $+2.2$ on \textsc{Countdown}. The single draw explains the difference. $T = 0.9$ lowers it on five of six tasks, by up to $4.2$ points, while \ose{} keeps it or raises it ($-0.3$ to $+2.5$). On RACE, with four options, weaker draws still leave the correct letter as the most frequent answer, so the vote does not suffer; on \textsc{MATH500} and \textsc{Countdown}, where the correct answer is rare, weaker draws remove it from the pool and the vote cannot recover it (Proposition~\ref{prop:vote}).
\end{revblock}

\section{GRPO details}
\label{app:grpo-grad}

\begin{figure}[h]
\centering
\includegraphics[width=0.62\linewidth]{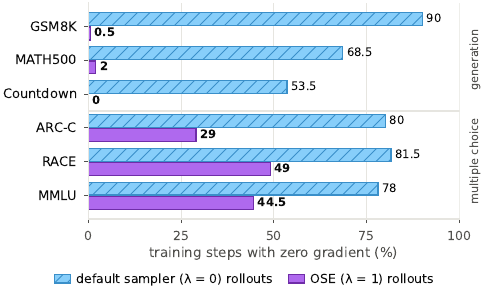}
\caption{Share of GRPO training steps with zero gradient on Dream, default-sampler ($\lambda=0$) rollouts against \ose{}($\lambda=1$) rollouts, both at $T=0.1$; mean over seeds. A step has zero gradient when all 8 of its groups are unanimous. \ose{} removes almost every dead step on the generation tasks and about half of them on multiple choice.}
\label{fig:deadsteps}
\end{figure}

\paragraph{Dead steps.} With default-sampler rollouts, 54--90\% of the training steps carry no gradient: every group in the step is all-correct or all-wrong (Figure~\ref{fig:deadsteps}). With \ose{} rollouts the share falls to 0--2\% on GSM8K, MATH500 and Countdown, and to 29--49\% on ARC-C, RACE and MMLU. On multiple choice the answer space is four letters, so unanimous groups remain common even with order diversity; this is why the test accuracy there does not move (\S\ref{sec:rl}).

GRPO setting is: Dream, LoRA $r=128$ ($\alpha=64$), learning rate $3\times10^{-6}$, 8 prompts $\times$ 8 rollouts per step, uniform sequence-level credit, no importance weights, three seeds. Rollouts at $T=0.1$ with top-$k$ 50 and no top-p, under the default order ($\lambda=0$) or under \ose{}($\lambda=1$); the held-out evaluation is one draw per prompt on the evaluation set with the default sampler ($\lambda=0$, $T=0.1$, top-p 0.9), which is why the training accuracy starts below the held-out accuracy. MATH500 300 steps (micro-batch 2); Countdown 190; GSM8K, ARC-C, MMLU, RACE 150. A mixed group is one whose 8 rollouts do not all get the same reward. At the last step the paired held-out differences (\ose{} minus default-sampler rollouts, mean over seeds, 95\% CIs over prompts) are MATH500 +7.6 $[+3.8, +11.4]$, Countdown +8.5 $[+3.6, +13.4]$, GSM8K +2.7 $[+0.8, +4.7]$, RACE +1.0 $[-1.8, +3.8]$, ARC-C +0.4 $[-1.4, +2.2]$, MMLU $-0.4$ $[-4.8, +4.2]$. Accuracy of the training rollouts, averaged over the first 50 and over the last 50 steps (default-sampler / \ose{} rollouts): MATH500 26.6 $\rightarrow$ 25.8 / 25.0 $\rightarrow$ 36.8; Countdown 22.6 $\rightarrow$ 25.8 / 19.3 $\rightarrow$ 33.4; GSM8K 36.2 $\rightarrow$ 38.9 / 48.6 $\rightarrow$ 50.2; ARC-C 90.3 $\rightarrow$ 90.0 / 89.6 $\rightarrow$ 89.9; RACE 88.2 $\rightarrow$ 88.5 / 87.0 $\rightarrow$ 88.4; MMLU 85.2 $\rightarrow$ 86.4 / 85.5 $\rightarrow$ 86.0. Control at rollout temperature $0.7$: the mixed-group fraction is 0.84 with either order on Countdown, so order diversity has nothing to add there; the effect belongs to the deterministic regime in which these models are deployed.

\section{Cost}
\label{app:cost}



An \ose{} draw costs the same as a default draw, the same forward passes, with a different commit set. On one H100 at batch 64 ($K=L=256$, ARC-C), a Dream rollout takes about 3.1\,s with the default sampler and with \ose{}($\lambda=1$) (3.16 / 3.13\,s against 3.13 / 3.12\,s), while a \hex{} draw takes 9.4--11.0\,s at either temperature. That is, 3--3.5$\times$ more in our implementation. Dream at $T=0.5$--$1.0$ runs in the same time per rollout but emits 9--48 content tokens instead of about 220 (the collapse of \S\ref{sec:diagnosis}). As for scoring, the answer-span score costs 0.08\,s per candidate, and the full-response scores 0.03--0.37\,s (1--12\% of a draw). The majority vote is free.

\section{The credit-assignment study that preceded this work}
\label{app:credit}

Before \ose{} we tried to turn the same trajectories into per-token credit for RL, with a counterfactual oracle (CRN-coupled re-rollouts from intermediate canvases) to validate the free signals. The oracle has a resolution floor $z\sqrt{2\sigma^2(1-\rho)/m}$ (0.30 at $m=8$ re-rollouts). The free signals (stability, entropy, flip counts) located consequential commits but not their sign, and every reweighting scheme, including a published one, lost to uniform credit; a rewind-and-repair variant also failed. The trajectory tells you \emph{where} a decision is made, not \emph{which way} it should go; \ose{} uses it for the former.




\begingroup\color{black}
\section{When is the vote right? Measuring the vote condition}
\label{app:vote}

Proposition~\ref{prop:vote} splits the vote into two halves: the correct share $p_\star$ and the top-wrong share $w$. Here we measure both on the existing draws of the two main arms of \cref{tab:main} (default sampler and \ose{}($\lambda = 1$), full test sets, seeds 0 and 1; Dream $N = 16$, LLaDA $N = 8$, with LLaDA's \ose{} draws cut to the first 8 so that both arms have the same $N$). No new generation is involved. Per prompt, $p_\star$ is the share of the $N$ draws whose answer is correct and $w$ the share on the most frequent wrong answer. An unparsable draw is neither, as in the vote, so $p_\star + w$ can be below $1$. The vote is right when $p_\star > w$, wrong when $p_\star < w$, and a tie when $p_\star = w$; on Countdown most ties are prompts where no draw gives a parsable answer. The vote breaks ties arbitrarily, so the ``right'' share here is slightly below the vote@$N$ of \cref{tab:main}.

\begin{figure}[h]
\centering
\includegraphics[width=0.75\linewidth]{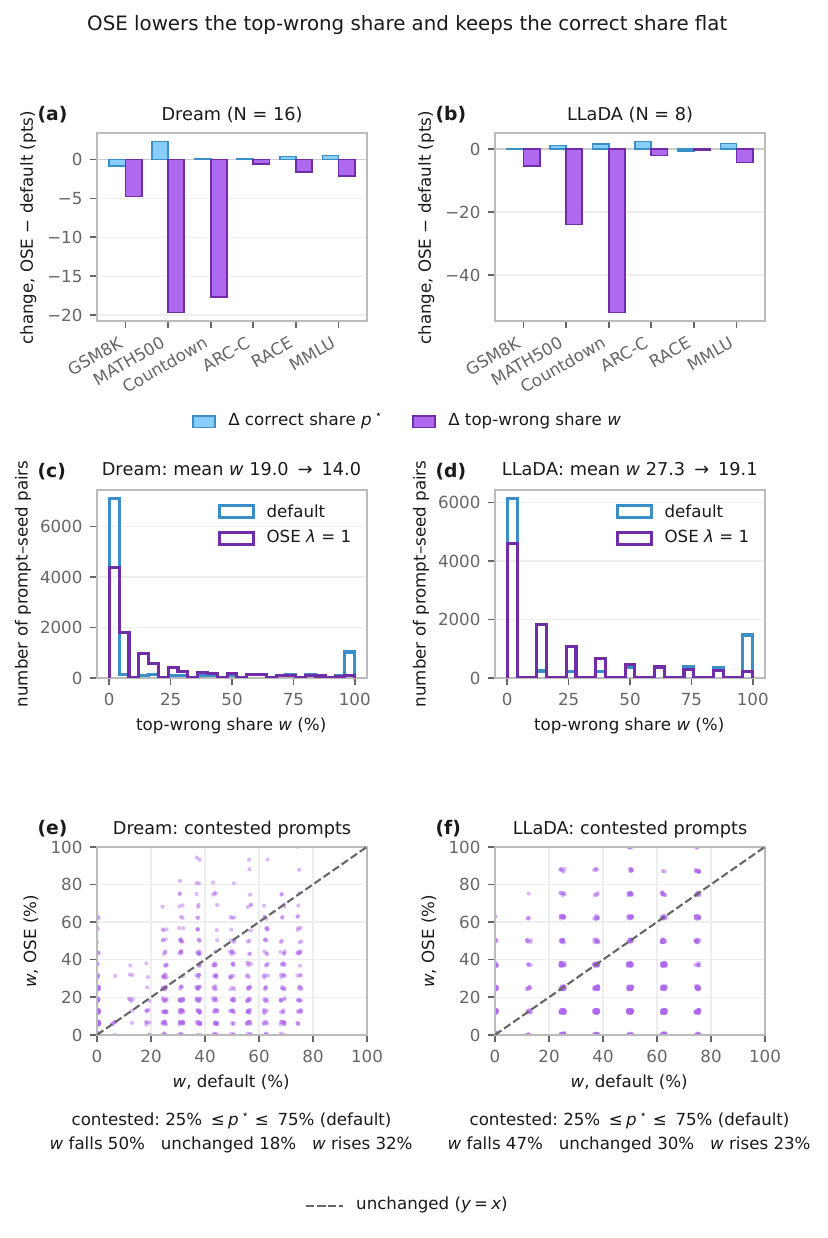}
\caption{Correct share $p_\star$ and top-wrong share $w$, default sampler against \ose{}($\lambda = 1$), on the main-result draws (Dream $N = 16$, LLaDA $N = 8$). \textbf{(a, b)} Change per task: $p_\star$ stays flat, $w$ falls. \textbf{(c, d)} Distribution of $w$ over prompts: most prompts where all draws agree on one wrong answer ($w = 100\%$) disappear; the mean $w$ falls from $19.0$ to $14.0$ (Dream) and from $27.3$ to $19.1$ (LLaDA). \textbf{(e, f)} Per prompt, on contested prompts ($25\% \le p_\star \le 75\%$ under the default sampler): $w$ falls on more prompts than it rises (Dream $50\%$ vs $32\%$, LLaDA $47\%$ vs $23\%$).}
\label{fig:vote}
\end{figure}

\paragraph{The correct share does not move; the top-wrong share does.}
\cref{tab:vote} gives both halves for all twelve model--task pairs. The mean $p_\star$ changes by $-0.9$ to $+2.3$ points, while the mean $w$ falls on every pair, by $0.5$ to $52$ points. The clearest case is Dream Countdown: $p_\star$ goes from $15.2$ to $15.3$, $w$ from $27.3$ to $9.7$, and the share of prompts with a right vote from $15.2$ to $54.9$. So \ose{} does not make single draws more often right; it breaks up the wrong answers, as Proposition~\ref{prop:vote} requires if the single draw is to stay unchanged. Most of the gain comes from prompts where all default draws agree on one wrong answer ($w = 100\%$, Figure~\ref{fig:vote}c, d), which no vote can fix. Because the vote is decided per prompt, the two means need not be ordered as the votes are: on LLaDA Countdown the mean $p_\star$ ($19.5$) is still below the mean $w$ ($19.9$) under \ose{}, yet the share of right votes doubles.

\begin{table}[h]
\centering\scriptsize
\caption{The vote condition per task, default $\rightarrow$ \ose{}($\lambda = 1$). $p_\star$ and $w$ are means over prompts (\%). The last three columns are the share of prompts (\%) where the vote is right ($p_\star > w$), tied ($p_\star = w$) or wrong ($p_\star < w$). Seeds 0 and 1 of \cref{tab:main}.}
\label{tab:vote}
\resizebox{\linewidth}{!}{%
\begin{tabular}{llcccccc}
\toprule
model & task & prompts & correct share $p_\star$ & top-wrong share $w$ & right & tie & wrong \\
\midrule
Dream & GSM8K     & 1319 & 82.6 $\rightarrow$ 81.7 & 16.4 $\rightarrow$ 11.7 & 82.4 $\rightarrow$ 88.4 & 0.3 $\rightarrow$ 0.9 & 17.3 $\rightarrow$ 10.7 \\
Dream & MATH500   & 500  & 32.8 $\rightarrow$ 35.1 & 35.0 $\rightarrow$ 15.3 & 38.6 $\rightarrow$ 56.7 & 10.8 $\rightarrow$ 4.6 & 50.6 $\rightarrow$ 38.7 \\
Dream & Countdown & 256  & 15.2 $\rightarrow$ 15.3 & 27.3 $\rightarrow$ 9.7  & 15.2 $\rightarrow$ 54.9 & 57.4 $\rightarrow$ 13.3 & 27.3 $\rightarrow$ 31.8 \\
Dream & ARC-C     & 1172 & 85.9 $\rightarrow$ 85.9 & 10.6 $\rightarrow$ 10.0 & 88.1 $\rightarrow$ 90.9 & 1.1 $\rightarrow$ 0.6 & 10.8 $\rightarrow$ 8.5 \\
Dream & RACE      & 500  & 79.8 $\rightarrow$ 80.2 & 15.0 $\rightarrow$ 13.4 & 82.2 $\rightarrow$ 86.2 & 1.6 $\rightarrow$ 1.6 & 16.2 $\rightarrow$ 12.2 \\
Dream & MMLU      & 1140 & 65.1 $\rightarrow$ 65.6 & 23.5 $\rightarrow$ 21.5 & 68.6 $\rightarrow$ 74.2 & 3.7 $\rightarrow$ 1.4 & 27.8 $\rightarrow$ 24.4 \\
\midrule
LLaDA & GSM8K     & 1319 & 77.0 $\rightarrow$ 76.8 & 20.5 $\rightarrow$ 14.9 & 76.2 $\rightarrow$ 82.1 & 1.8 $\rightarrow$ 2.1 & 22.0 $\rightarrow$ 15.9 \\
LLaDA & MATH500   & 500  & 35.1 $\rightarrow$ 36.2 & 48.5 $\rightarrow$ 24.5 & 34.9 $\rightarrow$ 43.8 & 2.1 $\rightarrow$ 6.6 & 63.0 $\rightarrow$ 49.6 \\
LLaDA & Countdown & 256  & 18.0 $\rightarrow$ 19.5 & 71.8 $\rightarrow$ 19.9 & 18.2 $\rightarrow$ 38.3 & 6.8 $\rightarrow$ 16.4 & 75.0 $\rightarrow$ 45.3 \\
LLaDA & ARC-C     & 1172 & 77.3 $\rightarrow$ 79.6 & 15.7 $\rightarrow$ 13.6 & 80.6 $\rightarrow$ 85.4 & 2.6 $\rightarrow$ 1.9 & 16.9 $\rightarrow$ 12.7 \\
LLaDA & RACE      & 500  & 79.2 $\rightarrow$ 78.5 & 14.5 $\rightarrow$ 14.0 & 83.0 $\rightarrow$ 85.2 & 2.5 $\rightarrow$ 2.3 & 14.5 $\rightarrow$ 12.5 \\
LLaDA & MMLU      & 1140 & 57.8 $\rightarrow$ 59.5 & 33.7 $\rightarrow$ 29.4 & 59.1 $\rightarrow$ 63.9 & 4.3 $\rightarrow$ 3.1 & 36.6 $\rightarrow$ 33.1 \\
\bottomrule
\end{tabular}}
\end{table}

\paragraph{Fixes and breaks.}
\cref{tab:voteflip} pairs each prompt with itself under the two samplers. \ose{} turns a wrong vote into a right one $1.7$ to $8.8$ times more often than the reverse ($2.6$--$8.8\times$ on Dream, $1.7$--$3.9\times$ on LLaDA). On the prompts it fixes, both halves move, because the margin has to cross zero. On the prompts it breaks, the cause is the opposite of a fix: the correct draws disappear ($p_\star$ falls by $43$ to $95$ points on average), while $w$ rises less. This is the risk of moving a draw off a good trajectory, and it is the cost that Proposition~\ref{prop:mi} bounds.

\begin{table}[h]
\centering\scriptsize
\caption{Paired per prompt (prompt--seed pairs), default $\rightarrow$ \ose{}($\lambda = 1$). ``Fixed'': the vote goes from wrong to right; ``broken'': from right to wrong. The last four columns are the mean change (points) of $p_\star$ and $w$ on the fixed and on the broken prompts.}
\label{tab:voteflip}
\resizebox{\linewidth}{!}{%
\begin{tabular}{llcccccc}
\toprule
model & task & pairs & fixed & broken & fixed / broken & fixed: $\Delta p_\star$ / $\Delta w$ & broken: $\Delta p_\star$ / $\Delta w$ \\
\midrule
Dream & GSM8K     & 2638 & 196 & 38 & 5.2 & $+53.2$ / $-66.1$ & $-56.7$ / $+38.6$ \\
Dream & MATH500   & 1000 & 210 & 29 & 7.2 & $+37.8$ / $-38.1$ & $-47.8$ / $+20.5$ \\
Dream & Countdown & 512  & 229 & 26 & 8.8 & $+23.6$ / $-26.0$ & $-94.7$ / $+12.0$ \\
Dream & ARC-C     & 2344 & 107 & 40 & 2.7 & $+58.5$ / $-49.6$ & $-48.0$ / $+40.5$ \\
Dream & RACE      & 1000 & 65  & 25 & 2.6 & $+51.9$ / $-45.0$ & $-42.8$ / $+25.2$ \\
Dream & MMLU      & 2280 & 208 & 79 & 2.6 & $+47.8$ / $-35.0$ & $-52.3$ / $+43.4$ \\
\midrule
LLaDA & GSM8K     & 2638 & 217 & 61 & 3.6 & $+54.3$ / $-59.6$ & $-62.9$ / $+44.9$ \\
LLaDA & MATH500   & 1000 & 130 & 41 & 3.2 & $+41.9$ / $-54.9$ & $-59.8$ / $+27.4$ \\
LLaDA & Countdown & 512  & 139 & 36 & 3.9 & $+36.0$ / $-71.9$ & $-83.0$ / $+21.9$ \\
LLaDA & ARC-C     & 2344 & 176 & 62 & 2.8 & $+58.4$ / $-45.2$ & $-53.6$ / $+47.2$ \\
LLaDA & RACE      & 1000 & 53  & 31 & 1.7 & $+59.4$ / $-47.9$ & $-50.0$ / $+47.6$ \\
LLaDA & MMLU      & 2280 & 200 & 92 & 2.2 & $+51.5$ / $-45.5$ & $-54.2$ / $+40.9$ \\
\bottomrule
\end{tabular}}
\end{table}
\endgroup


\begin{revblock}
\section{Block decoding with a tuned temperature}
\label{app:blockgrid}

\hex{} combines two things: a block schedule, which decodes the response left to right in blocks, and a raised temperature. To separate them from the block-size cycling of \hex, we decode Dream with one fixed block size, $b \in \{32, 64\}$, and the default order inside each block ($\lambda = 0$), and sweep the temperature $T \in \{0.1, 0.3, 0.5, 0.7, 0.9, 1.0\}$ on the six tasks (\cref{tab:blockgrid_vote,tab:blockgrid_pass}). Blocks are added to Dream as in Appendix~\ref{app:setup}; $b = L$ is byte-identical to the default sampler.

\paragraph{Blocks alone give no diversity.} At the default $T = 0.1$ (run on \textsc{GSM8K}, \textsc{Countdown} and ARC-C), blocks raise the answer diversity only to $0.04$--$0.18$ (default sampler: $0.00$--$0.05$) and the vote by at most $+5.2$ points. Their main effect is protective where they keep the end-of-text tail out of reach, so a raised temperature no longer collapses the output (\S\ref{sec:diagnosis}). The diversity of block decoding comes from the temperature.

\paragraph{With a tuned temperature, blocks are a strong baseline.} Taking the best block size and temperature for each task, block decoding reaches $-0.7$ to $+8.5$ vote@8 points over \ose{}($\lambda = 1$): $+2.7$ on \textsc{GSM8K}, $-0.7$ on \textsc{MATH500}, $+8.5$ on \textsc{Countdown}, $+2.2$ on ARC-C, $+2.5$ on MMLU and $+3.0$ on RACE. The largest gap is on \textsc{Countdown}, where blocks also fix the answer format: $80\%$ of draws parse at $b = 32$, $T = 0.7$, against $47\%$ for \ose{}. On 200 prompts, gaps of $2$--$3$ points are within the confidence interval.

\paragraph{But the temperature must be tuned, and a wrong one breaks long generation.} The best cell changes by task: $T = 0.3$ on RACE, $0.5$ on ARC-C, $0.7$ on \textsc{GSM8K}, \textsc{MATH500} and \textsc{Countdown}, and $0.9$ on MMLU. On \textsc{MATH500} the single draw falls from $37.5$ at $T = 0.3$ to $19.1$ at $T = 0.9$ (\hex's default) and $11.6$ at $T = 1.0$, the parse rate falls to $43\%$, and the vote to $45.0$ and $34.3$. Over its range, block $32$ moves the \textsc{MATH500} vote by $23$ points ($T = 0.3$--$1.0$), while \ose{} moves it by $10$ points ($\lambda = 0.5$--$4$, \cref{tab:sweep}). On \textsc{MATH500}, \ose{} has the highest vote and pass@8 ($58.2$ and $69.8$), with a single draw ($38.7$) within $0.5$ points of the best cell.

\paragraph{The two are substitutes, and \ose{} repairs a too-high temperature.} In the same grid with $\lambda > 0$, adding \ose{}($\lambda = 1$) on top of a well-tuned block decoder ($b = 32$, $T = 0.7$) changes the vote by $-1.7$ to $+0.8$ points. At a too-high temperature it repairs part of the loss on long generation: on \textsc{MATH500}, $+6.0$ vote and $+5.9$ single draw at $b = 32$, $T = 1.0$, and $+9.8$ and $+7.4$ at $b = 64$, $T = 1.0$.

\begin{table}[h]
\centering\scriptsize
\caption{Block decoding with a tuned temperature ($\lambda=0$): vote@8 / single-draw accuracy. Dream, 200 prompts, $N=8$ draws, single seed; the default and \ose{} rows are re-run with the grid. MMLU is a stratified 200-prompt subset, so its numbers differ from \cref{tab:sweep}.}
\label{tab:blockgrid_vote}
\resizebox{\linewidth}{!}{%
\begin{tabular}{lcccccc}
\toprule
sampler & \textsc{GSM8K} & \textsc{MATH500} & \textsc{Countdown} & ARC-C & MMLU & RACE \\
\midrule
default ($\lambda=0$, $T=0.1$, no blocks) & 80.5 / 81.1 & 42.5 / 35.6 & 13.0 / 13.0 & 83.0 / 81.6 & 67.2 / 62.3 & 82.0 / 79.9 \\
\midrule
block 32, $T=0.3$ & 83.2 / 81.9 & 53.5 / 37.5 & 38.3 / 16.3 & 89.3 / 86.8 & 68.3 / 63.4 & 89.8 / 84.7 \\
block 32, $T=0.5$ & 87.0 / 82.7 & 57.2 / 38.5 & 47.5 / 19.1 & 92.0 / 86.0 & 69.8 / 63.0 & 87.7 / 81.9 \\
block 32, $T=0.7$ & 90.7 / 82.9 & 57.5 / 35.0 & 51.3 / 22.1 & 91.3 / 84.1 & 71.8 / 63.8 & 88.2 / 81.3 \\
block 32, $T=0.9$ & 90.5 / 81.8 & 45.0 / 19.1 & 46.2 / 21.1 & 91.2 / 84.0 & 73.2 / 62.5 & 87.8 / 81.2 \\
block 32, $T=1.0$ & 90.2 / 80.8 & 34.3 / 11.6 & 45.0 / 20.8 & 91.0 / 82.6 & 72.3 / 62.7 & 88.5 / 80.6 \\
\midrule
block 64, $T=0.3$ & 83.0 / 82.4 & 54.2 / 39.2 & 30.5 / 14.1 & 89.2 / 86.4 & 71.5 / 66.1 & 88.0 / 84.1 \\
block 64, $T=0.5$ & 85.8 / 81.8 & 55.8 / 37.1 & 50.0 / 22.2 & 91.2 / 81.9 & 68.8 / 62.5 & 88.0 / 80.3 \\
block 64, $T=0.7$ & 89.0 / 80.9 & 55.8 / 33.5 & 50.8 / 24.6 & 91.3 / 79.0 & 71.7 / 63.3 & 88.0 / 78.6 \\
block 64, $T=0.9$ & 90.5 / 82.1 & 46.2 / 21.3 & 46.5 / 22.7 & 91.5 / 84.5 & 70.7 / 63.2 & 89.0 / 81.1 \\
block 64, $T=1.0$ & 89.5 / 80.7 & 35.0 / 12.7 & 46.5 / 21.0 & 91.0 / 84.6 & 70.0 / 62.3 & 86.0 / 80.9 \\
\midrule
\ose{} ($\lambda=1$, $T=0.1$, no blocks) & 88.0 / 82.2 & 58.2 / 38.7 & 42.8 / 15.0 & 89.8 / 84.5 & 70.7 / 62.8 & 87.8 / 82.2 \\
\bottomrule
\end{tabular}}
\end{table}

\begin{table}[h]
\centering\scriptsize
\caption{Block decoding with a tuned temperature ($\lambda=0$): pass@8 / answer diversity (Gini--Simpson). Same runs as \cref{tab:blockgrid_vote}.}
\label{tab:blockgrid_pass}
\resizebox{\linewidth}{!}{%
\begin{tabular}{lcccccc}
\toprule
sampler & \textsc{GSM8K} & \textsc{MATH500} & \textsc{Countdown} & ARC-C & MMLU & RACE \\
\midrule
default ($\lambda=0$, $T=0.1$, no blocks) & 85.0 / 0.03 & 48.5 / 0.21 & 13.0 / 0.00 & 87.0 / 0.05 & 71.0 / 0.12 & 87.5 / 0.07 \\
\midrule
block 32, $T=0.3$ & 88.8 / 0.09 & 66.3 / 0.54 & 55.5 / 0.54 & 93.8 / 0.09 & 80.5 / 0.22 & 93.8 / 0.12 \\
block 32, $T=0.5$ & 94.5 / 0.15 & 69.2 / 0.57 & 73.2 / 0.70 & 96.5 / 0.13 & 88.0 / 0.29 & 93.5 / 0.15 \\
block 32, $T=0.7$ & 96.5 / 0.19 & 69.5 / 0.59 & 77.7 / 0.77 & 97.3 / 0.16 & 89.7 / 0.31 & 93.5 / 0.16 \\
block 32, $T=0.9$ & 95.8 / 0.20 & 57.0 / 0.49 & 77.8 / 0.79 & 96.8 / 0.16 & 92.0 / 0.34 & 95.3 / 0.18 \\
block 32, $T=1.0$ & 97.2 / 0.23 & 43.2 / 0.37 & 77.2 / 0.79 & 97.0 / 0.18 & 93.8 / 0.36 & 96.0 / 0.19 \\
\midrule
block 64, $T=0.3$ & 87.3 / 0.07 & 68.2 / 0.51 & 48.8 / 0.54 & 94.3 / 0.09 & 81.5 / 0.19 & 91.5 / 0.09 \\
block 64, $T=0.5$ & 93.2 / 0.15 & 70.0 / 0.58 & 77.2 / 0.75 & 95.8 / 0.17 & 88.0 / 0.28 & 93.5 / 0.17 \\
block 64, $T=0.7$ & 95.2 / 0.20 & 69.7 / 0.61 & 78.2 / 0.76 & 96.8 / 0.23 & 91.0 / 0.32 & 93.5 / 0.21 \\
block 64, $T=0.9$ & 96.5 / 0.21 & 59.5 / 0.55 & 78.8 / 0.78 & 96.8 / 0.16 & 92.5 / 0.33 & 95.5 / 0.19 \\
block 64, $T=1.0$ & 97.2 / 0.22 & 45.3 / 0.46 & 74.0 / 0.79 & 97.8 / 0.16 & 92.5 / 0.35 & 96.0 / 0.18 \\
\midrule
\ose{} ($\lambda=1$, $T=0.1$, no blocks) & 95.7 / 0.18 & 69.8 / 0.58 & 64.3 / 0.59 & 96.3 / 0.14 & 88.2 / 0.32 & 95.0 / 0.21 \\
\bottomrule
\end{tabular}}
\end{table}
\end{revblock}


\begin{revblock}
\section{Decoupled temperature: separating the token draw from the order}
\label{app:decoupled}

In Dream's sampler one temperature does two jobs: it tempers the token draw, and it tempers the confidence scores that rank the masked positions. Raising it therefore changes both \emph{what} is written and \emph{where} it is written. To separate the two, we built a \emph{decoupled} sampler that computes the ranking at the default $T_{\text{rank}} = 0.1$ and draws tokens at $T_{\text{tok}}$. At $T_{\text{tok}} = 0.1$ it takes the original code path and is byte-identical to the default sampler. With $T_{\text{rank}}$ fixed, the realised order does not change with $T_{\text{tok}}$: the leftmost-commit share stays at $0.98$ at every $T_{\text{tok}}$, while the coupled sampler drops it to $0.38$ at $T = 0.7$. So any change in \cref{tab:decoupled_vote,tab:decoupled_pass} comes from the token draw alone.

\paragraph{The collapse comes from temperature in the ranking.} At $T = 0.7$ the coupled sampler writes $9$--$29$ content tokens and its vote falls (\textsc{GSM8K} $24.8$), because the end-of-text tail is the most confident region and is committed first (\S\ref{sec:diagnosis}). The decoupled sampler keeps 170–380 content tokens on \textsc{Countdown}, ARC-C and MMLU at every $T_{\text{tok}}$, as the default sampler does. Standard self-consistency therefore fails with the \emph{default, coupled} sampler, not for dLLMs in general.

\paragraph{With the ranking protected, token temperature is a strong baseline on short answers.} At $T_{\text{tok}} = 0.7$, the vote is $91.5$ on \textsc{GSM8K}, $91.0$ on ARC-C, $71.5$ on MMLU and $89.0$ on RACE, against $88.0$, $89.8$, $70.7$ and $86.8$ for \ose{}.

\paragraph{But the best token temperature changes by task, and a high one costs the single draw.} The best $T_{\text{tok}}$ is $0.5$ on \textsc{Countdown} and MMLU, $0.5$--$0.7$ on ARC-C, $0.7$ on RACE and $1.0$ on \textsc{GSM8K}. At $T_{\text{tok}} = 1.0$ the single draw falls below the default sampler on three of five tasks (by $1.8$ to $3.7$ points); \ose{} moves it by $-1.7$ to $+2.9$. On \textsc{Countdown}, the task with the most headroom, the best decoupled vote is $41.0$, against $42.8$ for \ose{} at its fixed $\lambda = 1$.

\paragraph{Order and token noise are substitutes.} Adding \ose{}($\lambda = 1$) on top of a decoupled $T_{\text{tok}}$ changes the vote by $-3.0$ to $+3.3$ points at $T_{\text{tok}} \le 0.7$, with no consistent sign, and lowers it at $T_{\text{tok}} = 1.0$ on \textsc{GSM8K}, \textsc{Countdown} and MMLU (\textsc{Countdown} $-7.5$). Once the token draw already supplies the diversity, perturbing the order adds little, as the vote condition predicts (\S\ref{sec:aggregate}).

\begin{table}[h]
\centering\scriptsize
\caption{Decoupled temperature on Dream: the ranking is computed at $T_{\text{rank}} = 0.1$ and only the token draw uses $T_{\text{tok}}$; vote@8 / single-draw accuracy. 200 prompts, $N = 8$, one to two seeds per cell. MMLU is a stratified 200-prompt subset.}
\label{tab:decoupled_vote}
\resizebox{\linewidth}{!}{%
\begin{tabular}{lcccccc}
\toprule
sampler & \textsc{GSM8K} & \textsc{MATH500} & \textsc{Countdown} & ARC-C & MMLU & RACE \\
\midrule
decoupled, $T_{\text{tok}}=0.1$ (= default) & 80.5 / 81.1 & 42.5 / 35.6 & 13.0 / 13.0 & 83.0 / 81.6 & 67.2 / 62.3 & 82.0 / 79.9 \\
decoupled, $T_{\text{tok}}=0.3$ & 86.0 / 82.1 & 56.5 / 33.4 & 38.5 / 13.5 & 90.0 / 83.4 & 70.5 / 61.0 & 85.5 / 81.1 \\
decoupled, $T_{\text{tok}}=0.5$ & 88.5 / 82.8 & 55.0 / 29.2 & 41.0 / 15.6 & 91.0 / 84.4 & 72.0 / 61.4 & 88.0 / 81.1 \\
decoupled, $T_{\text{tok}}=0.7$ & 91.5 / 82.7 & 50.5 / 23.5 & 39.0 / 14.9 & 91.0 / 83.4 & 71.5 / 61.2 & 89.0 / 81.1 \\
decoupled, $T_{\text{tok}}=1.0$ & 93.0 / 79.3 & 23.0 / 4.9 & 38.0 / 13.0 & 89.5 / 82.3 & 71.8 / 58.6 & 87.5 / 77.8 \\
\midrule
decoupled + \ose{}, $T_{\text{tok}}=0.1$ (= \ose{}) & 88.0 / 82.2 & 58.2 / 38.7 & 42.8 / 15.0 & 89.8 / 84.5 & 70.7 / 62.0 & 86.8 / 78.2 \\
decoupled + \ose{}, $T_{\text{tok}}=0.3$ & 89.0 / 82.3 & 57.5 / 37.6 & 41.8 / 13.6 & 91.0 / 84.0 & 67.5 / 60.4 & 87.5 / 81.7 \\
decoupled + \ose{}, $T_{\text{tok}}=0.5$ & 91.0 / 82.1 & --- & 39.5 / 14.9 & 90.2 / 84.8 & 73.2 / 62.2 & 88.0 / 81.4 \\
decoupled + \ose{}, $T_{\text{tok}}=0.7$ & 89.5 / 79.4 & --- & 40.2 / 14.0 & 90.2 / 83.4 & 70.2 / 60.1 & 89.2 / 80.2 \\
decoupled + \ose{}, $T_{\text{tok}}=1.0$ & 90.0 / 76.4 & --- & 30.5 / 10.6 & 90.5 / 81.6 & 69.5 / 58.6 & 87.8 / 77.8 \\
\bottomrule
\end{tabular}}
\end{table}

\begin{table}[h]
\centering\scriptsize
\caption{Same runs as \cref{tab:decoupled_vote}: pass@8 / answer diversity (Gini--Simpson).}
\label{tab:decoupled_pass}
\resizebox{\linewidth}{!}{%
\begin{tabular}{lcccccc}
\toprule
sampler & \textsc{GSM8K} & \textsc{MATH500} & \textsc{Countdown} & ARC-C & MMLU & RACE \\
\midrule
decoupled, $T_{\text{tok}}=0.1$ (= default) & 85.0 / 0.03 & 48.5 / 0.21 & 13.0 / 0.00 & 87.0 / 0.05 & 71.0 / 0.12 & 87.5 / 0.07 \\
decoupled, $T_{\text{tok}}=0.3$ & 92.5 / 0.15 & 65.0 / 0.57 & 60.0 / 0.56 & 95.0 / 0.14 & 87.5 / 0.31 & 93.2 / 0.15 \\
decoupled, $T_{\text{tok}}=0.5$ & 96.0 / 0.18 & 67.0 / 0.60 & 66.5 / 0.61 & 96.5 / 0.16 & 90.0 / 0.35 & 94.0 / 0.17 \\
decoupled, $T_{\text{tok}}=0.7$ & 96.0 / 0.18 & 63.0 / 0.53 & 64.0 / 0.64 & 96.5 / 0.17 & 93.5 / 0.36 & 95.5 / 0.18 \\
decoupled, $T_{\text{tok}}=1.0$ & 98.5 / 0.26 & 26.5 / 0.22 & 62.5 / 0.67 & 96.5 / 0.19 & 92.5 / 0.40 & 95.0 / 0.23 \\
\midrule
decoupled + \ose{}, $T_{\text{tok}}=0.1$ (= \ose{}) & 95.7 / 0.18 & 69.8 / 0.58 & 64.3 / 0.59 & 96.3 / 0.14 & 88.2 / 0.32 & 95.0 / 0.21 \\
decoupled + \ose{}, $T_{\text{tok}}=0.3$ & 97.5 / 0.19 & 72.5 / 0.59 & 63.0 / 0.60 & 96.0 / 0.15 & 89.5 / 0.33 & 93.5 / 0.16 \\
decoupled + \ose{}, $T_{\text{tok}}=0.5$ & 97.0 / 0.20 & --- & 64.2 / 0.62 & 95.8 / 0.14 & 90.0 / 0.33 & 95.0 / 0.17 \\
decoupled + \ose{}, $T_{\text{tok}}=0.7$ & 95.5 / 0.23 & --- & 63.7 / 0.63 & 96.0 / 0.16 & 90.8 / 0.36 & 95.2 / 0.20 \\
decoupled + \ose{}, $T_{\text{tok}}=1.0$ & 98.0 / 0.29 & --- & 55.8 / 0.64 & 97.8 / 0.21 & 94.0 / 0.40 & 96.0 / 0.23 \\
\bottomrule
\end{tabular}}
\end{table}
\end{revblock}


\begin{revblock}
\section{Generality: two more dLLMs}
\label{app:newmodels}

We test \ose{} on two more dLLMs that differ from Dream and LLaDA in domain, architecture and sampler: \texttt{Stable-DiffCoder-8B-Instruct}, a code model whose default sampler is deterministic, and \texttt{LLaDA2.0-mini}, a mixture-of-experts model whose default sampler is stochastic and already near the ceiling on our tasks. Together they cover the regime \ose{} targets and one outside it. Each model is decoded with its own default sampler, which \ose{} perturbs only in the choice of positions; at $\lambda = 0$ our implementation reproduces each model's own \texttt{generate()} byte for byte.

\subsection{Stable-DiffCoder-8B-Instruct}
\label{app:stablediffcoder}

\paragraph{Sampler.} Tokens are greedy ($T = 0$), the commit order follows the confidence ranking, and at each step every position above a confidence threshold of $0.95$ is committed (at least one). The default sampler is therefore exactly deterministic: on every benchmark and every run, all 16 draws of a problem give the same execution result, so vote@16 equals pass@1 and pass@16 equals pass@1. Its temperature is also \emph{decoupled by construction}: the token is drawn as $\operatorname{argmax}(\text{logits} + \text{Gumbel}/T)$, while the ranking uses the softmax of the raw logits. So the raised-temperature arm here is the decoupled baseline of Appendix~\ref{app:decoupled}.

\paragraph{Vote and metrics.} The vote executes every candidate program on the example calls given in the task and groups programs by their outputs; a problem with no executable candidate counts as wrong. We report pass@1 (the test suite), vote@16 over all problems, the \emph{key rate} (share of draws that yield an executable key) and the number of distinct keys per problem. MBPP uses the full test set (500 problems), MBPP+ 200 problems, HumanEval all 164; 16 draws per problem. $\lambda = 2$ was first selected on 50 MBPP+ prompts; we report it next to $\lambda = 1$, the value used for every other model.

\begin{table}[h]
\centering\scriptsize
\caption{Stable-DiffCoder-8B-Instruct, 16 draws, mean over runs (MBPP and HumanEval three, MBPP+ two). Raised temperature: $T = 0.7$. ``Matched'' vote: the problems on which every arm can vote (MBPP+ 176, HumanEval 59). pass@16 is an oracle upper bound (any draw passes the tests).}
\label{tab:stablediffcoder}
\resizebox{\linewidth}{!}{%
\begin{tabular}{lcccccccccc}
\toprule
& \multicolumn{4}{c}{MBPP (500)} & \multicolumn{3}{c}{MBPP+ (200)} & \multicolumn{3}{c}{HumanEval (164)} \\
\cmidrule(lr){2-5}\cmidrule(lr){6-8}\cmidrule(lr){9-11}
sampler & pass@1 & vote@16 & key rate & distinct & pass@1 & vote@16 & matched vote & pass@1 & pass@16 & matched vote \\
\midrule
default ($\lambda = 0$, $T = 0$) & 63.8 & 63.8 & 90.6 & 0.91 & 69.5 & 67.0 & 76.1 & 75.0 & 75.0 & 89.8 \\
raised temperature           & 63.0 & 70.4 & 90.8 & 1.85 & 70.1 & 74.2 & 76.3 & 75.8 & 91.3 & 90.8 \\
\ose{} $\lambda = 2$         & 64.0 & 69.7 & 92.2 & 1.61 & 71.4 & 74.9 & 77.1 & 76.1 & 91.0 & 90.5 \\
\ose{} $\lambda = 1$         & \textbf{65.1} & \textbf{70.6} & \textbf{92.9} & 1.48 & \textbf{71.8} & 74.1 & 76.6 & \textbf{76.8} & 91.0 & 90.2 \\
\bottomrule
\end{tabular}}
\end{table}

\paragraph{Results.} \cref{tab:stablediffcoder} shows the same picture as on Dream. Self-consistency gains nothing over the deterministic default. \ose{}($\lambda = 1$) matches the vote gain of temperature (MBPP $+6.8$ vs $+6.6$; MBPP+ $+7.1$ vs $+7.2$) and is the only method that raises pass@1 on every benchmark ($+1.3$, $+2.3$ and $+1.8$ points), while temperature lowers it on MBPP ($-0.8$). It does so with fewer distinct answers than temperature (MBPP $1.48$ vs $1.85$ per problem), and its draws are executable more often (key rate $92.9\%$ vs $90.8\%$), so the gain does not come from spreading the draws wider. On HumanEval, $89$ of the $164$ problems have no example calls, so no execution vote is possible; pass@16 shows that \ose{} adds as much diversity as temperature ($91.0$ vs $91.3$, from $75.0$) while keeping the highest pass@1. $\lambda = 1$ beats $\lambda = 2$ on pass@1 on all three benchmarks, so the value fixed for the other models also works here.


\subsection{LLaDA2.0-mini}
\label{app:llada2}

\paragraph{Sampler.} \texttt{LLaDA2.0-mini} is a 16B mixture-of-experts model (256 experts, 8 active). Its sampler differs from the others in two ways: the temperature is \emph{coupled} (the ranking is computed on the tempered distribution, so raising $T$ changes both the token and the position), and the number of commits per step is adaptive. We decode at generation length 512 with blocks of 32 and 32 steps per block; 230 of 252 steps have more than one masked position to choose from, so the order has room to move.

\paragraph{Choice of $\lambda$.} We chose $\lambda$ on 20 held-out \textsc{Countdown} training prompts with 8 draws (\cref{tab:llada2lambda}). $\lambda = 0.5$ is the only value that improves on the default on every measure; larger values lower accuracy, parse rate and the end-of-text rate together, while the outputs grow longer. With adaptive commits, a larger perturbation moves the order further from the trajectories that finish.

\begin{table}[h]
\centering\scriptsize
\caption{LLaDA2.0-mini, choice of $\lambda$ on 20 held-out \textsc{Countdown} training prompts, 8 draws (160 draws per arm).}
\label{tab:llada2lambda}
\begin{tabular}{lccccc}
\toprule
arm & accuracy & vote@8 & parse & end-of-text & content tokens \\
\midrule
default ($\lambda = 0$) & 76.2 & 95.0 & 76.2 & 86.3 & 307.6 \\
$\lambda = 0.5$ & \textbf{78.1} & 95.0 & \textbf{79.4} & \textbf{90.0} & 300.6 \\
$\lambda = 1$ & 67.5 & 95.0 & 67.5 & 80.0 & 322.3 \\
$\lambda = 2$ & 58.1 & 95.0 & 59.4 & 76.9 & 341.6 \\
\bottomrule
\end{tabular}
\end{table}

\paragraph{Results.} \cref{tab:llada2} pairs each arm with the default sampler on the same prompts and the same run (200 prompts, 8 draws). With $\lambda = 0.5$, \ose{} never lowers the vote ($0.0$ to $+2.5$ points) and keeps the single draw within one point on \textsc{GSM8K} and \textsc{MATH500}, where the raised temperature costs up to $4.5$ points. On \textsc{Countdown} both lose $2$--$5$ points of single draw. The gains are small because this default is already stochastic and near the ceiling: its vote is about $93\%$ on \textsc{GSM8K} and $98\%$ on \textsc{Countdown}, so no method, temperature included, has room to add. $\lambda = 1$ and $\lambda = 2$ lower the single draw on every task, and the end-of-text rate falls with them ($\lambda = 2$: $-3$ to $-13$ points), which is the same mechanism as in \cref{tab:llada2lambda}. This model is therefore the case the Limitations describe: when the default sampler is already stochastic and near the ceiling, order and temperature are substitutes, both gain little, and a smaller $\lambda$ is needed.

\begin{table}[h]
\centering\scriptsize
\caption{LLaDA2.0-mini, change against the default sampler on the same prompts: $\Delta$ single draw / $\Delta$ vote@8, mean over two runs. 200 prompts, 8 draws. Raised temperature: $T = 0.7$. Default level: \textsc{GSM8K} single $89.9$, vote $92.8$; \textsc{MATH500} $48.6$, $54.5$; \textsc{Countdown} $77.6$, $98.3$.}
\label{tab:llada2}
\begin{tabular}{lccc}
\toprule
arm & \textsc{GSM8K} & \textsc{MATH500} & \textsc{Countdown} \\
\midrule
raised temperature     & $\phantom{+}0.0$ / $+1.5$ & $-4.5$ / $+1.1$ & $-2.3$ / $-0.3$ \\
\ose{} $\lambda = 0.5$ & $-0.1$ / $+0.5$ & $+0.3$ / $+1.3$ & $-3.8$ / $+0.6$ \\
\ose{} $\lambda = 1$   & $-0.4$ / $+0.5$ & $-2.5$ / $+1.0$ & $-8.1$ / $+0.3$ \\
\ose{} $\lambda = 2$   & $-4.0$ / $-1.8$ & $-9.4$ / $-1.5$ & $-19.4$ / $-1.3$ \\
\bottomrule
\end{tabular}
\end{table}

\end{revblock}


\begin{revblock}
\section{Other order perturbations: local against global}
\label{app:ablation}

\ose{} perturbs the \emph{rank} of each masked position in the sampler's own ranking. To test whether this specific form matters, we compare it with four other ways to choose the commit positions. Only that choice changes: the token sampler, the number of commits per step and the number of draws are the same in every arm.
\begin{itemize}[leftmargin=*,itemsep=1pt,topsep=2pt]
\item \emph{Local}, staying close to the sampler's ranking. \textbf{Uniform within top-$k$} ($k = 2, 4$): at each commit, pick uniformly among the $k$ highest-ranked positions ($k = 1$ is the default). \textbf{One random commit}: perturb only the first step that commits a token, then follow the default order.
\item \emph{Global}, able to commit any position. \textbf{Softmax over confidence}: pick position $i$ with probability $\propto \mathrm{conf}_i^{1/T_{\text{pos}}}$, where $\mathrm{conf}_i$ is the sampler's confidence at $i$ and $T_{\text{pos}}$ is a temperature over positions; $T_{\text{pos}} \to 0$ recovers the default order. This is close to the position temperature of \citet{olausson2026twotemps}. \textbf{Uniformly random order.}
\end{itemize}
All arms use Dream with its default token sampler ($T = 0.1$, top-$p$ $0.9$, top-$k$ $50$) at $L = K = 256$ on every task, including \textsc{MATH500}, whose main results use $L = 512$; the default and \ose{} rows are recomputed at these settings. 200 prompts, 8 draws, mean over runs (\cref{tab:ablation}).

\begin{table}[h]
\centering\scriptsize
\caption{Order perturbations on Dream at $L = K = 256$: vote@8 / single-draw accuracy, 200 prompts, 8 draws, mean over runs.}
\label{tab:ablation}
\resizebox{\linewidth}{!}{%
\begin{tabular}{llcccc}
\toprule
method & type & \textsc{GSM8K} & \textsc{MATH500} & \textsc{Countdown} & ARC-C \\
\midrule
default ($\lambda = 0$) & --- & 82.2 / 81.9 & 48.7 / 46.3 & 15.0 / 13.6 & 83.2 / 81.6 \\
\midrule
\ose{} $\lambda = 1$ (Plackett--Luce on ranks) & local & 88.0 / 82.2 & 51.7 / 41.7 & 42.1 / 14.6 & 90.6 / 85.6 \\
uniform within top-2 & local & 87.5 / 82.9 & 49.5 / 39.8 & 45.4 / 15.2 & 90.4 / 85.1 \\
uniform within top-4 & local & 88.0 / 82.8 & 56.7 / 42.3 & 39.6 / 14.1 & 90.5 / 85.0 \\
one random commit (first step only) & local & 87.9 / 81.6 & 54.7 / 42.3 & 39.0 / 22.8 & 91.0 / 85.9 \\
\midrule
softmax over confidence, $T_{\text{pos}} = 0.1$ & global & 60.3 / 44.4 & 30.2 / 20.6 & 36.4 / 16.7 & 88.7 / 82.3 \\
softmax over confidence, $T_{\text{pos}} = 0.2$ & global & 58.0 / 43.9 & 31.6 / 20.3 & 36.4 / 16.6 & 89.0 / 82.6 \\
softmax over confidence, $T_{\text{pos}} = 0.5$ & global & 57.0 / 43.2 & 29.2 / 19.3 & 34.0 / 15.5 & 89.0 / 83.2 \\
softmax over confidence, $T_{\text{pos}} = 1.0$ & global & 54.2 / 42.2 & 30.8 / 20.1 & 32.6 / 15.0 & 88.9 / 82.8 \\
uniformly random order & global & 56.1 / 42.5 & 29.0 / 19.2 & 31.3 / 13.9 & 89.0 / 82.3 \\
\bottomrule
\end{tabular}}
\end{table}

\paragraph{Locality is what matters.} Every local arm keeps the single draw (\textsc{GSM8K} $81.6$--$82.9$, against $81.9$ for the default) and raises the vote on every task, clearly on \textsc{GSM8K}, \textsc{Countdown} and ARC-C (for example \textsc{Countdown} $39.0$--$45.4$ against $15.0$), less on \textsc{MATH500} at $L = 256$ ($+0.8$ to $+8.0$). Every global arm roughly halves the single draw on \textsc{GSM8K} ($42.2$--$44.4$) and on \textsc{MATH500} ($19.2$--$20.6$): it commits the end-of-text tail early, and the outputs are truncated (on \textsc{Countdown}, $43$--$44$ characters per output for the global arms, against $756$--$781$ for top-$k$).

\paragraph{Why a softmax over scores is global at every $T_{\text{pos}}$.} The confidences are close to $1$ at many positions, so even at $T_{\text{pos}} = 0.1$ the softmax spreads the commit over many positions. Lowering $T_{\text{pos}}$ recovers the default order only near zero ($100\%$ identical commit orders at $T_{\text{pos}} = 0.001$, $33\%$ at $0.05$, $0\%$ at $0.5$), and the family never passes through a useful local regime. Locality has to come from the rank, which is why \ose{} perturbs ranks rather than scores (\S\ref{sec:order-dist}).

Changing only the first committing step gives most of the vote gain of the full perturbation, and on \textsc{Countdown} it raises the single draw from $13.6$ to $22.8$. Trajectories branch early: a small push at the start is enough to reach a different answer.

A uniform choice within the top-$k$ ranks works as well on some tasks (top-2 on \textsc{Countdown}, top-4 on \textsc{MATH500}), but the best $k$ changes by task, and top-2 is the weakest local arm on \textsc{MATH500}. We keep Plackett--Luce because it is one continuous parameter that contains the default ($\lambda = 0$) and moves smoothly towards a random order, and one value ($\lambda = 1$) is never the weakest local arm on any task. The principle is local randomisation around the sampler's own ranking; Plackett--Luce is its simplest one-parameter form.
\end{revblock}


\begin{revblock}
\section{Order-diverse GRPO: more tasks, a block baseline, label-free rewards and DAPO}
\label{app:grpo_more}

This appendix extends the GRPO results of \S\ref{sec:rl} and Appendix~\ref{app:grpo} in four directions: two more tasks, a block-decoding rollout baseline, a reward that uses no labels, and DAPO's dynamic sampling.

\paragraph{Setup.} Dream with the GRPO recipe of Appendix~\ref{app:grpo} (LoRA, 8 prompts $\times$ 8 rollouts per step, uniform credit, no importance weights), 300 steps. Tasks: \textsc{Countdown}, \textsc{MATH500}, MBPP+ and Zebra puzzles from Reasoning Gym ($L = 512$). Rollout samplers: the default order ($\lambda = 0$), semi-autoregressive blocks of 32 tokens (block-32), and \ose{} ($\lambda = 1$), all at $T = 0.1$. Rewards: \emph{gold} (the task verifier) and \emph{label-free}, where a rollout gets reward 1 when its answer equals the plurality answer of its own group of 8, so no label is used. For code, two programs give the same answer when they return the same values on the task's example calls; the returned values are never compared with expected outputs. $\Delta$ is the held-out accuracy under the \emph{default} decoder minus the base model on the same prompts, averaged over the last three evaluations and paired per prompt, with a 95\% bootstrap CI.

\begin{table}[h]
\centering\scriptsize
\caption{Order-diverse GRPO, $\Delta$ held-out accuracy (points) under the default decoder against the base model, mean over runs, 95\% CI. Gold-reward results on \textsc{Countdown} and \textsc{MATH500} are in \S\ref{sec:rl} and Appendix~\ref{app:grpo}. Base accuracy: \textsc{Countdown} $15.2$, \textsc{MATH500} $34.6$, MBPP+ $48.5$, Zebra $8.0$.}
\label{tab:grpo_more}
\resizebox{\linewidth}{!}{%
\begin{tabular}{lcccccc}
\toprule
& \textsc{Countdown} & \textsc{MATH500} & \multicolumn{2}{c}{MBPP+} & \multicolumn{2}{c}{Zebra} \\
\cmidrule(lr){2-2}\cmidrule(lr){3-3}\cmidrule(lr){4-5}\cmidrule(lr){6-7}
rollouts & label-free & label-free & gold & label-free & gold & label-free \\
\midrule
default ($\lambda = 0$) & $-0.9$ [$-2.9$, $+1.0$] & $-2.6$ [$-5.5$, $+0.3$] & $+0.0$ [$+0.0$, $+0.0$] & $+1.7$ [$-0.7$, $+4.2$] & $+0.0$ [$+0.0$, $+0.0$] & $+0.0$ [$+0.0$, $+0.0$] \\
block-32 & $+6.3$ [$+1.6$, $+10.9$] & $-1.9$ [$-4.9$, $+1.1$] & $+2.7$ [$-1.1$, $+6.6$] & $+4.0$ [$+0.3$, $+7.8$] & $-2.2$ [$-8.3$, $+3.3$] & $+0.3$ [$-5.7$, $+5.7$] \\
\ose{} $\lambda = 1$ & $\mathbf{+12.1}$ [$+7.3$, $+16.6$] & $\mathbf{+0.8}$ [$-2.4$, $+3.8$] & $\mathbf{+5.8}$ [$+1.7$, $+9.9$] & $\mathbf{+5.2}$ [$+1.4$, $+9.1$] & $\mathbf{+11.2}$ [$+5.5$, $+16.7$] & $\mathbf{+14.2}$ [$+8.0$, $+20.2$] \\
\bottomrule
\end{tabular}}
\end{table}

\begin{figure}[h]
\centering
\includegraphics[width=\linewidth]{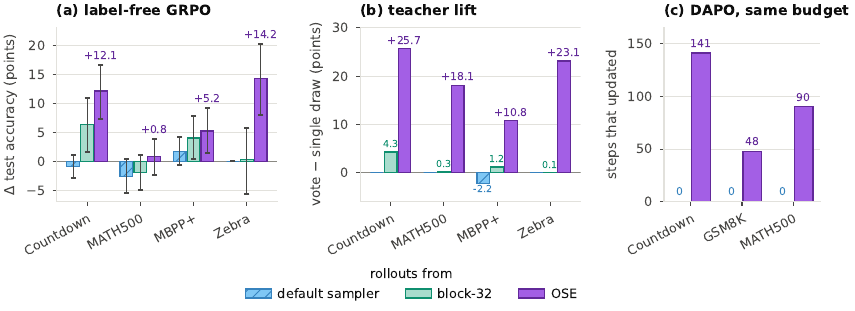}
\caption{Order-diverse GRPO on Dream. \textbf{(a)} Label-free GRPO: gain over the base model under the default decoder, with 95\% CIs (\cref{tab:grpo_more}). \textbf{(b)} Teacher lift: accuracy of the group's plurality vote minus single-draw accuracy during training (\cref{tab:teacher}). \textbf{(c)} DAPO at the same rollout budget: steps that updated the model (\cref{tab:dapo}).}
\label{fig:grpo_more}
\end{figure}

\paragraph{\ose{} rollouts make label-free RL work.} With default rollouts almost every group is unanimous, so the gradient is almost zero and the policy does not move ($|\Delta| \le 2.6$). \ose{} gives the largest gain in every column of \cref{tab:grpo_more} (Figure~\ref{fig:grpo_more}a), and without labels it comes close to its gold-reward gain (MBPP+ $+5.2$ vs $+5.8$; Zebra $+14.2$ vs $+11.2$). On \textsc{MATH500} the label-free gain is small ($+0.8$, CI includes $0$). Block-32 helps on \textsc{Countdown} and MBPP+, but less than \ose{}, and not on \textsc{MATH500} or Zebra.

\paragraph{Why: the vote of \ose{} rollouts is a good teacher.} A label-free reward can only teach what the group's vote knows, so it helps when the vote is more often right than a single draw. \cref{tab:teacher} and Figure~\ref{fig:grpo_more}b measure this \emph{teacher lift} during training. Under the default order the draws of a group are identical (diversity $\approx 0$), so the vote equals the single draw and there is nothing to learn. \ose{} is the only sampler whose vote beats its single draw by $10$ to $26$ points on every task. Block-32 has two different failures: on \textsc{Countdown} its draws are as diverse as \ose{}'s and parse more often, but its parsing answers are half as accurate ($15.5\%$ vs $29.8\%$); on \textsc{MATH500} only $27\%$ of its draws parse at all. A useful teacher needs diversity, parsable answers and accurate answers at the same time, and only \ose{} has all three on every task.

\begin{table}[h]
\centering\scriptsize
\caption{The label-free teacher, averaged over training steps and runs. Teacher lift = accuracy of the group's plurality vote minus single-draw accuracy, same policy and step. Mixed groups: share of groups whose rewards are not all equal (the only ones with a gradient).}
\label{tab:teacher}
\resizebox{\linewidth}{!}{%
\begin{tabular}{llcccccc}
\toprule
task & rollouts & vote acc. & single-draw acc. & teacher lift & diversity & parse & mixed groups \\
\midrule
\textsc{Countdown} & default & 13.3 & 13.3 & $+0.0$ & 0.000 & 39.3\% & 0.0\% \\
 & block-32 & 19.0 & 14.7 & $+4.3$ & 0.648 & 95.0\% & 93.6\% \\
 & \ose{} & 45.6 & 19.9 & $\mathbf{+25.7}$ & 0.651 & 66.7\% & 99.7\% \\
\midrule
\textsc{MATH500} & default & 36.0 & 36.0 & $+0.0$ & 0.001 & 73.3\% & 0.3\% \\
 & block-32 & 11.9 & 11.6 & $+0.3$ & 0.044 & 27.4\% & 8.3\% \\
 & \ose{} & 56.7 & 38.6 & $\mathbf{+18.1}$ & 0.511 & 81.7\% & 93.2\% \\
\midrule
MBPP+ & default & 44.0 & 46.2 & $-2.2$ & 0.001 & 67.4\% & 0.1\% \\
 & block-32 & 49.0 & 47.8 & $+1.2$ & 0.025 & 72.8\% & 16.2\% \\
 & \ose{} & 58.0 & 47.2 & $\mathbf{+10.8}$ & 0.175 & 73.4\% & 62.7\% \\
\midrule
Zebra & default & 5.3 & 5.3 & $+0.0$ & 0.000 & 19.0\% & 0.0\% \\
 & block-32 & 21.7 & 21.6 & $+0.1$ & 0.083 & 62.3\% & 19.8\% \\
 & \ose{} & 32.2 & 9.2 & $\mathbf{+23.1}$ & 0.287 & 46.7\% & 91.4\% \\
\bottomrule
\end{tabular}}
\end{table}

\paragraph{DAPO cannot rescue the default order.} DAPO's dynamic sampling~\citep{DBLP:conf/nips/YuZZYZYDFLLLLLL25} resamples prompts until it has eight groups with mixed rewards (at most 64 prompts per step), and a step that keeps no group makes no update. We run it with gold rewards and compare the two orders at the same rollout budget, the largest budget both reached (\cref{tab:dapo}, Figure~\ref{fig:grpo_more}c). Under the default order every group is unanimous, so DAPO keeps zero groups on every step, makes zero updates, and the held-out accuracy never moves from the base model. More budget cannot change this. With \ose{} rollouts every step finds its eight mixed groups from 8 to 25 prompts, so the same budget buys 141 updates instead of none on \textsc{Countdown}, 48 on \textsc{GSM8K} and 90 on \textsc{MATH500}. \textsc{Countdown}, the task with headroom, turns them into accuracy ($15.2 \rightarrow 18.8$); on \textsc{GSM8K} (base $83.9$) and \textsc{MATH500} the point is that training can start at all.

\begin{table}[h]
\centering\scriptsize
\caption{DAPO dynamic sampling at a matched rollout budget, gold rewards, mean over runs. A step that keeps no mixed group performs no update.}
\label{tab:dapo}
\resizebox{\linewidth}{!}{%
\begin{tabular}{llccccccc}
\toprule
task (budget) & rollouts & steps & steps that updated & prompts tried / step & groups kept / step & held-out acc., first $\rightarrow$ last & $\Delta$ \\
\midrule
\textsc{Countdown} (9{,}600) & default & 18 & 0 & 64.0 & 0.0 & $15.2 \rightarrow 15.2$ & $+0.0$ \\
 & \ose{} & 141 & 141 & 8.5 & 8.0 & $15.2 \rightarrow 18.8$ & $+3.6$ \\
\midrule
\textsc{GSM8K} (9{,}728) & default & 19 & 0 & 64.0 & 0.0 & $83.9 \rightarrow 83.9$ & $+0.0$ \\
 & \ose{} & 48 & 48 & 25.4 & 8.0 & $83.9 \rightarrow 84.2$ & $+0.3$ \\
\midrule
\textsc{MATH500} (12{,}800) & default & 25 & 0 & 64.0 & 0.0 & $42.4 \rightarrow 42.4$ & $+0.0$ \\
 & \ose{} & 90 & 90 & 18.4 & 8.0 & $42.4 \rightarrow 40.9$ & $-1.5$ \\
\bottomrule
\end{tabular}}
\end{table}

\paragraph{Limits.} The gains are on the task trained on. MBPP+-trained policies do not improve on HumanEval, under the default decoder against the base model ($39.0$): \ose{} $+1.4$ (gold) and $+1.2$ (label-free), block-32 $+2.2$ and $+1.8$, all with CIs that include $0$. On MBPP+, the example calls that define the code vote come from the task's test inputs, of which the prompt shows one per problem; the vote uses only the programs' own outputs on these inputs, never the expected outputs, so no label enters the reward, but the choice of inputs is informed by the test suite.
\end{revblock}

\end{document}